\documentclass{article}
\usepackage{epstopdf}

\usepackage{tikz}
\usepackage{xcolor}
\usepackage{geometry}
\usepackage{subcaption}
\usepackage{mathrsfs}
\usepackage{amssymb,newlfont,amsmath,amsthm}
\usepackage{tikz, tikz-3dplot}
\usepackage{hyperref}
\usepackage{url}
\usepackage{longtable}
\usepackage{esint}
\usepackage{xcolor}
\usepackage{epsfig}
\usepackage{tikz, pgf}
\usepackage{stmaryrd}
\usepackage{wasysym}
\SetSymbolFont{stmry}{bold}{U}{stmry}{m}{n} 
\usepackage{bm}
\usepackage{parskip}
\usetikzlibrary{arrows}
\usetikzlibrary{decorations}
\usetikzlibrary{decorations.pathmorphing}
\usetikzlibrary{calc}
\usepackage{multirow}
\usepackage{booktabs}
\usepackage{graphicx}
\usepackage{makecell}

\newtheorem{theorem}{Theorem}[section] 
\newtheorem{corollary}[theorem]{Corollary} 

\newtheorem{proposition}[theorem]{Proposition}
\newtheorem{lemma}[theorem]{Lemma}

\newtheorem{remark}[theorem]{Remark}
\newtheorem{assumption}[theorem]{Assumption}

\title{A Memory-Efficient Convolutional Backbone \\ for Operator Learning on Structured Grids}
\author{Kyoungjin Jung\thanks{Department of Mathematics, Ajou University, Suwon, Republic of Korea. Email: \tt{fned49@ajou.ac.kr}},
~Dongwook Shin\thanks{Department of Mathematics, Ajou University, Suwon, Republic of Korea. Email: \tt{dws@ajou.ac.kr}}}
\date{}

\begin{document}

\maketitle

\begin{abstract}
We introduce a new convolutional backbone for memory-efficient operator learning on structured grids.
Each block maintains a fixed hidden width through repeated cycles of standard, depthwise, and pointwise convolutions.
A linear pointwise projection at the end of each block reduces its output to a single scalar field for the next block.
With blockwise activation recomputation, the proposed backbone uses 96\% less peak memory than U-Net in the training benchmark on the finest two-dimensional grid tested.
On a fixed two-dimensional grid, we show that a single local convolutional block can approximate a sparse layer with finite element connectivity uniformly on compact input sets and that the network satisfies a conditional stability bound.
Ablation studies examine the convolution types, block count, hidden width, and number of cycles per block.
In two-dimensional Poisson experiments, DeepONet with the proposed branch achieves the lowest relative $H^1$ error with the fewest parameters among the three models tested.
As a coefficient predictor in NeuFENet and FE-CON, the backbone attains errors close to the finite element discretization error with substantially fewer parameters than U-Net.
For a three-dimensional Poisson problem, the proposed model's error also closely follows the FE discretization error.
A single coarse-grid Poisson model provides the initial parameters for deeper fine-grid models across four target problems, including the nonlinear Ginzburg--Landau equation.
Parameter transfer reduces the estimated target training time to the baseline loss threshold by 26--70\% with comparable test errors.
\end{abstract}

\section{Introduction}
Partial differential equations (PDEs) describe a wide range of phenomena in science and engineering.
Numerical methods, such as finite difference, finite volume, finite element methods, and their variations, provide systematic approaches to the numerical solution of PDEs.
They also offer theoretical results including convergence and stability analysis \cite{FEM_theory_Brenner2007, numerical_Quarteroni2017}.
Many applications require repeated PDE solutions for different coefficients, source terms, or boundary conditions.
Examples arise in parameter estimation, optimization, uncertainty quantification, and nonlinear problems.
Numerical methods provide accurate approximations, but their repeated application can become costly on fine grids and in high-dimensional discretizations.
This computational burden motivates surrogate models that approximate the dependence of PDE solutions on their input data.

Scientific machine learning offers several approaches to this task.
Physics-informed neural networks (PINNs) \cite{PINNs_Rassi_2019} incorporate differential equations and boundary conditions into the training objective.
Operator learning focuses on maps between input and output functions, such as the map from a coefficient field to the corresponding PDE solution.
DeepONet \cite{lu2021learning} represents such maps through branch and trunk networks, whereas the Fourier neural operator \cite{li2021fourier} parameterizes operator layers in Fourier space.
The broader neural operator framework also provides a function-space interpretation and theoretical foundations for approximation across discretizations \cite{JMLR:v24:21-1524}.
NeuFENet \cite{NeuFENet_Khara2024} and FEONet \cite{MR4888707} represent PDE solutions as linear combinations of prescribed finite element basis functions.
Their neural networks predict the coefficients of these expansions, so a separate trunk network is not required.
These methods differ in their network architectures and training objectives, but they share this approach to coefficient learning.

Despite the potential for rapid evaluation after training, the memory required during training can restrict the practical use of these methods.
A large parameter count increases the memory required for model weights, parameter gradients, and optimizer states.
Intermediate activations also contribute to peak training memory.
Activation checkpointing, also called rematerialization, reduces this cost by storing selected activations and recomputing intermediate values during backpropagation \cite{chen2016training}.
For fully connected networks, fine spatial discretizations and high-dimensional problems can substantially increase the parameter count through larger input or output dimensions.
Wider or deeper networks may also be needed to achieve sufficient approximation accuracy, with additional costs in parameters and memory.
These considerations motivate architectures that reduce the number of trainable parameters and maintain accurate solution predictions.

Several approaches exploit spatial structure to improve efficiency.
Fully convolutional networks \cite{Long_2015_CVPR} and U-Net \cite{ronneberger2015u} provide architectures for spatial prediction, and convolutional branches have also been incorporated into DeepONet \cite{Somdatta_DeepONet_CNN_2022} and FEONet \cite{MR4888707}.
Convolutional neural operators \cite{raonic2023convolutional} extend this approach to operator approximation with consistent continuous and discrete representations.
Mesh-informed neural networks (MINNs) \cite{Franco2023} and Sparse FEONet \cite{ko2026sparse} restrict connectivity through spatial locality.
MobileNets \cite{mobilenets} reduce computational requirements through depthwise separable convolutions, while MobileNetV2 \cite{mobilenetv2} combines narrow block interfaces with expanded hidden representations and linear projections.
MgNO \cite{he2024mgno} uses a multigrid structure to parameterize linear operators, while MG-TFNO \cite{kossaifi2023multi} uses tensor factorization and domain decomposition to improve computational efficiency.
Previous studies have transferred Fourier neural operator weights from coarse to fine grids \cite{lyu2023multifidelity} and adapted DeepONets to changes in geometry and model dynamics \cite{goswami2022transfer}.

In this work, we propose a memory-efficient convolutional architecture for operator learning on structured grids.
Each local block combines standard, depthwise, and pointwise convolutions through propagation cycles.
The channel width remains fixed within each block, and a final pointwise projection produces a single-channel output.
This design controls the internal feature width and limits the size of the representations passed between blocks.
We evaluate the proposed architecture within DeepONet, NeuFENet, and FE-CON.
Across all three frameworks, the proposed backbone substantially reduces the number of trainable parameters while maintaining comparable accuracy.
In the two-dimensional FE-CON benchmarks, the proposed backbone also uses less peak memory than U-Net both during inference and during training with rematerialization.
We also use a single coarse-grid Poisson model to initialize deeper fine-grid models for four target problems.

The main contributions are as follows.
\begin{itemize}
    \item \textbf{A new architecture.} We introduce local convolutional blocks with fixed internal channel widths and single-channel outputs.
    This design targets both parameter efficiency and compact representations between blocks.
    \item \textbf{Approximation and stability analysis.} We establish approximation results and a stability estimate on fixed grids through a connection with Sparse FEONet.
    \item \textbf{Evaluation across learning frameworks.} We compare backbone replacement in DeepONet, NeuFENet, and FE-CON on two-dimensional problems.
    For DeepONet, the trunk network remains unchanged.
    The experiments assess accuracy and parameter counts, with further comparisons against FEONet, Sparse FEONet, and MINNs.
    In separate FE-CON benchmarks, we compare the peak memory use of the proposed backbone and U-Net during inference and network updates.
    We also evaluate the proposed architecture on a three-dimensional problem.
    \item \textbf{Parameter transfer across grid resolutions.} We examine the reuse of convolutional parameters across grids. We compare the accuracy and training cost of fine-tuned models with those of models trained from random initialization.
\end{itemize}

The remainder of this paper introduces the problem setting and the proposed architecture, followed by the approximation and stability analysis.
The numerical experiments first examine backbone replacement in several learning frameworks and then compare the proposed approach with existing methods.
Further experiments investigate additional benchmark problems, parameter transfer, and a three-dimensional extension.

\section{Preliminaries}
This section introduces coefficient-based representations for operator learning and reviews the convolutional layers used in the proposed architecture.

\subsection{Coefficient-Based Representations for Operator Learning}
Several operator learning methods approximate PDE solutions through finite expansions with input-dependent coefficients:
$$\hat{u}(\boldsymbol{x}; v) = \sum_{j = 1}^r \underbrace{c_j(v)}_{\textrm{coefficient}} \hskip-18pt \overbrace{\psi_j(\boldsymbol{x})}^{\textrm{basis function}}.$$
Here, $v$ denotes the PDE input, such as a forcing term or a coefficient field, $\boldsymbol{x}$ denotes the spatial coordinate, and $r$ is the number of expansion terms.
In DeepONet \cite{lu2021learning}, the branch network predicts the coefficients, while each output component of the trunk network defines a spatial function that serves as a basis function.
Both networks are trained jointly.

Methods based on finite elements, such as NeuFENet \cite{NeuFENet_Khara2024}, FEONet \cite{MR4888707, ko2026sparse}, FE-CON \cite{jung2026numerically}, and MINNs \cite{Franco2023}, use prescribed finite element basis functions on a fixed mesh.
These methods therefore predict only the FE coefficients without a separate trunk network.
For problems with a fixed linear operator, the FE matrices can be precomputed and reused across input samples.
This precomputation can eliminate the need to evaluate the basis functions during training.

The training objective depends on the availability of reference solutions and the PDE structure.
All these representations support supervised training with a loss that measures the discrepancy between predicted and reference solutions.
For example, MINNs use the mean squared $L^2$ error for supervised training.
Physics-informed objectives instead incorporate the PDE and boundary conditions.
Standard physics-informed DeepONet evaluates strong-form PDE residuals through automatic differentiation with respect to spatial coordinates \cite{wang2021learning}.
NeuFENet uses a weighted Galerkin loss based on a variational energy functional, whereas FEONet and FE-CON minimize discrete Galerkin residuals.
For nonlinear problems, the objective can use the associated nonlinear discrete residual.

As in the image-based representations of NeuFENet and FE-CON, we sample input fields on structured grids and arrange them as two-dimensional images or three-dimensional tensors.
Each spatial index corresponds to a grid point, and distinct input fields occupy separate channels.
For FE-based learning methods with nodal basis functions, each output entry associated with an FE node represents its coefficient and thus the predicted nodal solution value.
Boundary degrees of freedom are treated according to the prescribed boundary conditions.
For DeepONet, a readout maps the convolutional output to a coefficient vector whose dimension matches that of the trunk network output.
These coefficients need not correspond to individual grid points.

Convolutions act on logical grid indices.
The physical mesh need not be orthogonal, provided that the indexing preserves local connectivity and the mesh remains valid and nondegenerate.
Finite element differentiation and quadrature must nevertheless account for the physical geometry.
With this distinction, the next subsection describes the convolutional layers for coefficient prediction through tensor operations.

\subsection{Convolutional Layer} \label{sec:conv_layer}

We first introduce the convolutional layers used in the proposed architecture.
For clarity, we describe the convolutional layers in two dimensions.
Feature maps are represented as tensors, $Z \in \mathbb{R}^{N_x \times N_y \times N_{\mathrm{ch}}}$, 
where $N_x$ and $N_y$ denote the numbers of pixels in the two spatial directions and $N_{\mathrm{ch}}$ denotes the number of channels.
We denote the spatial index by $(i, j)$ and the channel index by $c$.
Then, $Z_{i,j,c}$ denotes the feature value at pixel $(i, j)$ in channel $c$.
For both standard and depthwise $3 \times 3$ convolutions, we use the local offsets
$$(\alpha,\beta)\in\{-1,0,1\}^2.$$
Unless otherwise stated, all spatial convolutions use stride one and zero padding to preserve the spatial resolution.
We denote the activation function by $\sigma$.
In this paper, we use the SiLU activation.

\paragraph{Standard convolution.}
Let $Z \in \mathbb{R}^{N_x\times N_y \times N_{\mathrm{ch}}^{\mathrm{in}}}$ be an input feature map.
A standard $3\times 3$ convolution is defined by a kernel
$$K \in \mathbb{R}^{3\times3\times N_{\mathrm{ch}}^{\mathrm{in}}\times N_{\mathrm{ch}}^{\mathrm{out}}}$$
and a bias vector $\boldsymbol{k} \in \mathbb{R}^{N_{\mathrm{ch}}^{\mathrm{out}}}$.
The output feature map $\widetilde{Z} \in \mathbb{R}^{N_x\times N_y \times N_{\mathrm{ch}}^{\mathrm{out}}}$ is given by
\begin{equation}\label{standard_conv}
    \widetilde{Z}_{i,j,c'}
=
\sigma\!\left(
\sum_{\alpha=-1}^{1}
\sum_{\beta=-1}^{1}
\sum_{c=1}^{N_{\mathrm{ch}}^{\mathrm{in}}}
K_{\alpha,\beta,c,c'}
\, Z_{i+\alpha,j+\beta,c}
+
k_{c'}
\right).
\end{equation}
A standard convolution performs both spatial propagation and channel mixing.
The $3\times 3$ stencil collects information from neighboring spatial locations, and the summation over $c$ mixes all input channels.
The number of trainable parameters is
$N_{\mathrm{ch}}^{\mathrm{out}}(9N_{\mathrm{ch}}^{\mathrm{in}} + 1)$.

\paragraph{Depthwise convolution.}
A depthwise convolution applies an independent spatial convolution to each channel.
For an input feature map $Z \in \mathbb{R}^{N_x\times N_y \times N_{\mathrm{ch}}^{\mathrm{in}}}$, a depthwise $3\times 3$ convolution is defined by a kernel
\[
D \in \mathbb{R}^{3\times3\times N_{\mathrm{ch}}^{\mathrm{in}}}
\]
and a bias vector $\boldsymbol{d} \in \mathbb{R}^{N_{\mathrm{ch}}^{\mathrm{in}}}$.
The output feature map $\widetilde{Z} \in \mathbb{R}^{N_x\times N_y \times N_{\mathrm{ch}}^{\mathrm{in}}}$ is given by
\begin{equation} \label{depthwise_conv}
    \widetilde{Z}_{i,j,c}
=
\sigma\!\left(
\sum_{\alpha=-1}^{1}
\sum_{\beta=-1}^{1}
D_{\alpha,\beta,c}
\, Z_{i+\alpha,j+\beta,c}
+
d_c
\right).
\end{equation}
Thus, a depthwise convolution preserves the number of channels.
It performs local spatial propagation within each channel, but it does not mix information across different channels.
The number of trainable parameters is $10 N_{\mathrm{ch}}^{\mathrm{in}}$.

\paragraph{Pointwise convolution.}
For an input feature map $Z \in \mathbb{R}^{N_x\times N_y \times N_{\mathrm{ch}}^{\mathrm{in}}}$, a pointwise convolution is defined by a kernel
\[
P \in \mathbb{R}^{1\times1\times N_{\mathrm{ch}}^{\mathrm{in}}\times N_{\mathrm{ch}}^{\mathrm{out}}}
\]
and a bias vector $\boldsymbol{p} \in \mathbb{R}^{N_{\mathrm{ch}}^{\mathrm{out}}}$.
The output feature map $\widetilde{Z} \in \mathbb{R}^{N_x\times N_y \times N_{\mathrm{ch}}^{\mathrm{out}}}$ is given by 
\begin{equation}\label{pointwise_conv}
    \widetilde{Z}_{i,j,c'}
=
\sigma\!\left(
\sum_{c=1}^{N_{\mathrm{ch}}^{\mathrm{in}}}
P_{1,1,c,c'}
\, Z_{i,j,c}
+
p_{c'}
\right).
\end{equation}
A pointwise convolution mixes channel information at each spatial location, but it does not enlarge the spatial receptive field.
The number of trainable parameters is
$N_{\mathrm{ch}}^{\mathrm{out}}(N_{\mathrm{ch}}^{\mathrm{in}}+1)$.

\section{Methodology}

In this section, we introduce a memory-efficient convolutional architecture for coefficient prediction on structured grids.
The proposed network consists of several local convolutional blocks stacked in sequence.
The following subsection describes the local block and its use in FE-based learning methods and DeepONet.
We then explain the relation between the proposed network and finite-element local sparsity, with emphasis on how the local convolutional block differs from an explicit sparse layer in Sparse FEONet.
This connection motivates the layer-wise approximation analysis developed in the theoretical section.

\subsection{Network Architecture}\label{sec:network_architecture}

\begin{figure}
    \centering
    \includegraphics[width=\textwidth]{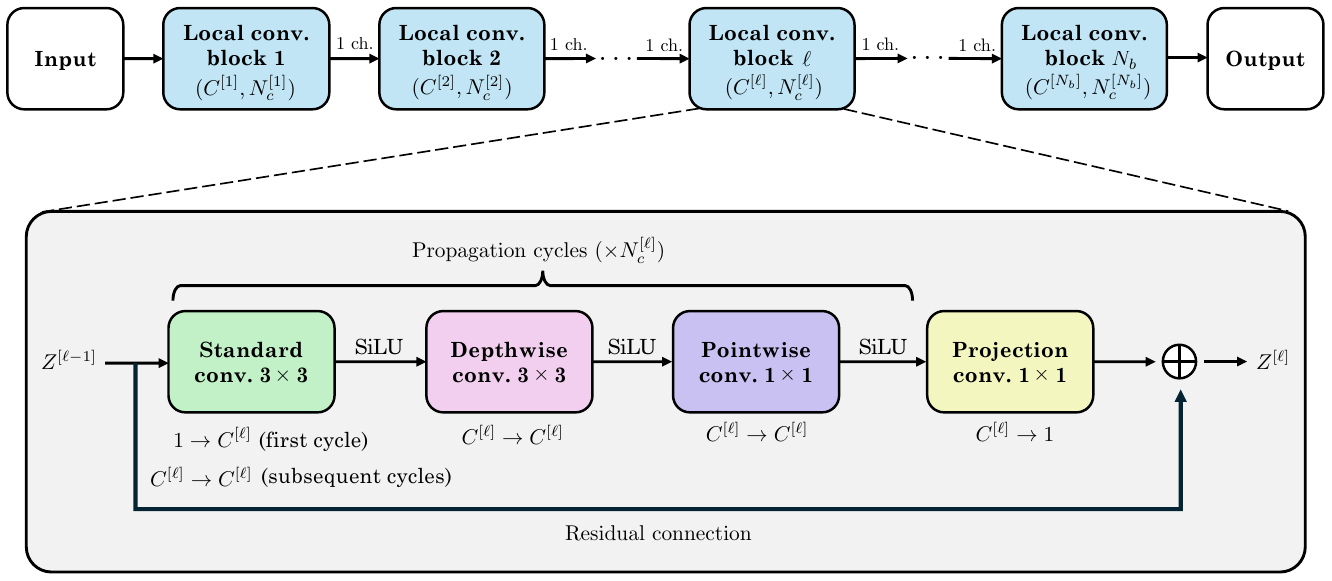}
    \caption{Backbone architecture of the proposed convolutional network. Each block preserves the spatial resolution and produces a single-channel feature map. The enlarged view shows a block with a single-channel input.}
    \label{fig:architecture}
\end{figure}

Figure~\ref{fig:architecture} illustrates the proposed convolutional operator network.
The network consists of $N_b$ local convolutional blocks stacked in sequence.
The first block accepts one or more input channels.
Every block returns a one-channel feature map, so all subsequent blocks have one input channel and one output channel.

The number of hidden channels $C^{[\ell]}$ and the number of propagation cycles $N_{c}^{[\ell]}$ may vary across blocks.
This design allows the network to repeatedly extract and mix local features while keeping the external block-to-block representation simple.

Let $Z^{[\ell]}$ denote the output of the $\ell$-th local convolutional block.
For the FE-based learning methods, the block sequence is written as
$$Z^{[\ell]} = \mathcal{B}_\ell(Z^{[\ell-1]}),\qquad \ell = 1, \dots, N_b,$$
where $\mathcal{B}_\ell$ denotes the $\ell$-th local convolutional block.
The network input represents the PDE input, with distinct input fields assigned to separate channels.
In the FE-based setting considered in the theoretical analysis, the input represents the finite-element load vector, and the final feature map represents the predicted finite-element coefficient vector.
For DeepONet, the proposed network can be used as the backbone of the branch network.
We concatenate the hidden features of the last block with its single-channel output and apply spatial pooling.
The pooled feature maps are flattened and passed through a fully connected readout.
The readout produces the coefficients of the solution expansion, and its output dimension matches that of the trunk network.

We now describe one local convolutional block.
For simplicity of notation, we omit the block index and write the number of hidden channels and the number of propagation cycles as $C$ and $N_c$, respectively.
We write the block input as
$Z^{(0)} = Z^{\textrm{in}} \in \mathbb{R}^{N_x \times N_y \times N_{\mathrm{ch}}^{\mathrm{in}}}.$
The number of input channels may exceed one in the first block and equals one in all subsequent blocks.
For $t = 1, \dots, N_c$, the output $Z^{(t)}$ of the $t$-th propagation cycle is given by
$$Z^{(t)} = \mathcal{C}_t(Z^{(t-1)}),$$
where $\mathcal{C}_t$ denotes the $t$-th propagation cycle.
Each propagation cycle sequentially applies a standard $3\times 3$ convolution \eqref{standard_conv}, a depthwise $3\times 3$ convolution \eqref{depthwise_conv}, and a pointwise $1\times 1$ convolution \eqref{pointwise_conv}.
Let $\mathcal{K}_t$, $\mathcal{D}_t$, and $\mathcal{P}_t$ denote these three convolutional layers, respectively.
Then
\begin{equation}\label{eq:propagation_cycle}
    \mathcal{C}_t = \mathcal{P}_t \circ \mathcal{D}_t \circ \mathcal{K}_t.
\end{equation}
Here, each convolutional layer includes its bias term and the SiLU activation, as described in Section~\ref{sec:conv_layer}.

In the first cycle, the standard convolution maps the input channels to a $C$-channel feature map.
For the remaining cycles, the dimension of feature maps is preserved.
Thus
$$Z^{(t)} \in \mathbb{R}^{N_x \times N_y \times C}, \qquad t = 1, \dots, N_c.$$
After the $N_c$ propagation cycles, a projection $1\times 1$ convolution $\mathcal{P}_{\textrm{proj}}$ maps the latent $C$-channel representation to a one-channel feature map:
$$(\mathcal{P}_{\textrm{proj}}(Z^{(N_c)}))_{i,j} = \sum_{c=1}^{C} P_{1,1,c,1} \, Z^{(N_c)}_{i,j,c} + p.$$
Here, $p\in\mathbb{R}$ denotes the bias of the projection layer.
Note that this is a pointwise convolution \eqref{pointwise_conv} without an activation function.
The block output is defined by
$$Z^{\textrm{out}} = \left\{\begin{array}{rl}\mathcal{P}_{\textrm{proj}}(Z^{(N_c)}) + Z^{\textrm{in}}, &\quad N_{\mathrm{ch}}^{\mathrm{in}} = 1, \\
\mathcal{P}_{\textrm{proj}}(Z^{(N_c)}), &\quad N_{\mathrm{ch}}^{\mathrm{in}} > 1.\end{array}\right.$$

Each local convolutional block returns a one-channel feature map through a latent representation of width $C$.
When the input has one channel, the block output is the sum of the projected feature map and the input.
If the network input has multiple channels, the first block omits the residual connection.
Subsequent blocks update the resulting field through local convolutional propagation.
Repeated blocks enlarge the effective spatial influence through the composition of these local updates.
The resulting architecture is fully convolutional in the sense that all learnable operations within its local blocks are convolutional.
The fully connected readout is an additional component of the DeepONet branch network.

\subsection{Relation to Sparse FEONet}\label{sec:relation_sparse_feonet}

The comparison below and the theoretical analysis in Section~\ref{sec:theory} concern the single-channel FE-based learning methods without pooling or a fully connected readout.

Sparse FEONet~\cite{ko2026sparse} reduces the computational cost of dense FEONet by exploiting the local support structure of finite-element basis functions.
For a given connectivity constant $C_\ell$, each node is connected only to nodes contained in the corresponding finite-element support expansion.
Hence, each layer is represented by a sparse weight matrix.
The nonzero entries of this sparse matrix are independent trainable weights, and the bias vector is also trainable.
In many cases, Sparse FEONet uses substantially fewer trainable parameters than a fully connected network and achieves comparable or even better accuracy.

\begin{figure}[t!]
\begin{center}
\begin{tikzpicture}[scale=0.7, transform shape]

\draw[fill=yellow!15] (-0.5,2.5)--(3.5,2.5)--(3.5,6.5)--(-0.5,6.5)--(-0.5,6.5);

\draw[fill=red!20] (-0.5,3.5)--(0.5,2.5)--(1.5,2.5)--(1.5,3.5)--(0.5,4.5)--(-0.5,4.5)--(-0.5,3.5);
\draw[fill=blue!20] (3.5,6.5)--(2.5,6.5)--(3.5,5.5)--(3.5,6.5);

\foreach \x in {-1,0,1,2,3,4} {
\draw[thick] (-1.5, 3.5+\x) -- (0.5+\x, 1.5);
\draw[thick] (4.5, 3.5+\x) -- (0.5+\x, 7.5);
  \foreach \y in {-1,0,1,2,3,4,5} {
    \draw[thick] (\x-0.5,\y+2.5) -- (\x+0.5,\y+2.5);
  }
}

\foreach \x in {-1,0,1,2,3,4,5} {
  \foreach \y in {-1,0,1,2,3,4} {
    \draw[thick] (\x-0.5,\y+2.5) -- (\x-0.5,\y+3.5);
  }
}

\foreach \x in {-1,0,1}{
    \draw[green, very thick] (-0.5,3.5+\x)--(1.5,3.5+\x);
    \draw[green, very thick] (2.5,6.5+\x)--(4.5,6.5+\x);
    \draw[green, very thick] (0.5+\x,2.5)--(0.5+\x,4.5);
    \draw[green, very thick] (3.5+\x,5.5)--(3.5+\x,7.5);
}

\foreach \x in {0,1,2,3,4} {
  \fill[draw=black, thick, fill=white] (-1.5,\x+2.5) circle (4pt);
  \fill[draw=black, thick, fill=white] (4.5,\x+2.5) circle (4pt);
  \fill[draw=black, thick, fill=white] (\x-0.5,1.5) circle (4pt);
  \fill[draw=black, thick, fill=white] (\x-0.5,7.5) circle (4pt);
  \foreach \y in {0,1,2,3,4} {
    \fill[black!100] (\x-0.5,\y+2.5) circle (4pt);  
  }
  \draw (\x-0.75, 2.45) node[below]{\the\numexpr \x+1\relax};
  \draw (\x-0.75, 3.45) node[below]{\the\numexpr \x+6\relax};
  \draw (\x-0.75, 4.45) node[below]{\the\numexpr \x+11\relax};
  \draw (\x-0.75, 5.45) node[below]{\the\numexpr \x+16\relax};
  \draw (\x-0.75, 6.45) node[below]{\the\numexpr \x+21\relax};
}
\fill[draw=black, thick, fill=white] (-1.5,1.5) circle (4pt);
\fill[draw=black, thick, fill=white] (-1.5,7.5) circle (4pt);
\fill[draw=black, thick, fill=white] (4.5,1.5) circle (4pt);
\fill[draw=black, thick, fill=white] (4.5,7.5) circle (4pt);

\draw[red, fill=red] (0.5,3.5) circle [radius = 4pt];
\draw[blue, fill=blue] (3.5,6.5) circle [radius = 4pt];

\foreach \x in {-1,0,1}{
    \foreach \y in {-1,0,1} {
        \draw[green, very thick] (0.5+\x,3.5+\y) circle [radius = 5pt];
        \draw[green, very thick] (3.5+\x,6.5+\y) circle [radius = 5pt];
    }
}

\foreach \x in {1,2,...,25} {
\draw[thick, fill=black!50] (7,-3+\x*0.4) circle [radius=0.1] node[left]{\the\numexpr 26-\x\relax};
\draw[thick, fill=black!50] (10,-3+\x*0.4) circle [radius=0.1] node[right]{\the\numexpr 26-\x\relax};
\draw[ultra thin, black!50] (7.1,-3+\x*0.4)--(9.9,-3+\x*0.4);
}

\foreach \y in {0,1,2,3}{
    \draw[ultra thin, black!50] (7.1, -2.6+\y*2)--(9.9,-2.2+\y*2);
    \draw[ultra thin, black!50] (7.1, -2.6+\y*2)--(9.9,-0.6+\y*2);
    \draw[ultra thin, black!50] (7.1, -0.6+\y*2)--(9.9,-2.2+\y*2);
    \draw[ultra thin, black!50] (7.1, -0.6+\y*2)--(9.9,-2.6+\y*2);

    \draw[ultra thin, black!50] (7.1, -1+\y*2)--(9.9,-1.4+\y*2);
    \draw[ultra thin, black!50] (7.1, -1+\y*2)--(9.9, 1+\y*2);
    \draw[ultra thin, black!50] (7.1, -1+\y*2)--(9.9,0.6+\y*2);
    \draw[ultra thin, black!50] (7.1, 1+\y*2)--(9.9, -1+\y*2);

    \draw[ultra thin, black!50] (7.1, 7.0-\y*0.4)--(9.9,6.6-\y*0.4);
    \draw[ultra thin, black!50] (7.1, 6.6-\y*0.4)--(9.9,7.0-\y*0.4);
    
    \foreach \x in {1,2,3}{
    \draw[ultra thin, black!50] (7.1, -2.6+2*\y+\x*0.4)--(9.9,-2.2+2*\y+\x*0.4);
    \draw[ultra thin, black!50] (7.1, -2.6+2*\y+\x*0.4)--(9.9,-3+2*\y+\x*0.4);
    \draw[ultra thin, black!50] (7.1, -2.6+2*\y+\x*0.4)--(9.9,-1+2*\y+\x*0.4);

    \draw[ultra thin, black!50] (7.1, -0.6+2*\y+\x*0.4)--(9.9,-2.6+2*\y+\x*0.4);
    \draw[ultra thin, black!50] (7.1, -2.6+2*\y+\x*0.4)--(9.9,-0.6+2*\y+\x*0.4);
    \draw[ultra thin, black!50] (7.1, -0.6+2*\y+\x*0.4)--(9.9,-2.2+2*\y+\x*0.4);
    }
}

\foreach \x in {1,2,...,25} {
\draw[thick, fill=black!50] (13,-3+\x*0.4) circle [radius=0.1] node[left]{\the\numexpr 26-\x\relax};
\draw[thick, fill=black!50] (16,-3+\x*0.4) circle [radius=0.1] node[right]{\the\numexpr 26-\x\relax};
\draw[ultra thin, black!50] (13.1,-3+\x*0.4)--(15.9,-3+\x*0.4);
}

\foreach \y in {0,1,2,3}{
    \draw[ultra thin, black!50] (13.1, -2.6+\y*2)--(15.9,-2.2+\y*2);
    \draw[ultra thin, black!50] (13.1, -2.6+\y*2)--(15.9,-0.6+\y*2);
    \draw[ultra thin, black!50] (13.1,-2.6+\y*2)--(15.9, -0.2+\y*2);
    \draw[ultra thin, black!50] (13.1, -0.6+\y*2)--(15.9,-2.2+\y*2);
    \draw[ultra thin, black!50] (13.1, -0.6+\y*2)--(15.9,-2.6+\y*2);

    \draw[ultra thin, black!50] (13.1, -1+\y*2)--(15.9,-1.4+\y*2);
    \draw[ultra thin, black!50] (13.1, -1+\y*2)--(15.9, 1+\y*2);
    \draw[ultra thin, black!50] (13.1, -1+\y*2)--(15.9,0.6+\y*2);
    \draw[ultra thin, black!50] (13.1,1+\y*2)--(15.9, -1.4+\y*2);
    \draw[ultra thin, black!50] (13.1, 1+\y*2)--(15.9, -1+\y*2);

    \draw[ultra thin, black!50] (13.1, 7.0-\y*0.4)--(15.9,6.6-\y*0.4);
    \draw[ultra thin, black!50] (13.1, 6.6-\y*0.4)--(15.9,7.0-\y*0.4);
    
    \foreach \x in {1,2,3}{
    \draw[ultra thin, black!50] (13.1, -2.6+2*\y+\x*0.4)--(15.9,-2.2+2*\y+\x*0.4);
    \draw[ultra thin, black!50] (13.1, -2.6+2*\y+\x*0.4)--(15.9,-3+2*\y+\x*0.4);
    \draw[ultra thin, black!50] (13.1, -2.6+2*\y+\x*0.4)--(15.9,-1+2*\y+\x*0.4);

    \draw[ultra thin, black!50] (13.1, -0.6+2*\y+\x*0.4)--(15.9,-2.6+2*\y+\x*0.4);
    \draw[ultra thin, black!50] (13.1, -2.6+2*\y+\x*0.4)--(15.9,-0.6+2*\y+\x*0.4);
    \draw[ultra thin, black!50] (13.1, -0.6+2*\y+\x*0.4)--(15.9,-2.2+2*\y+\x*0.4);

    \draw[ultra thin, black!50] (13.1, -0.6+2*\y+\x*0.4)--(15.9,-3+2*\y+\x*0.4);
    \draw[ultra thin, black!50] (13.1, -2.6+2*\y+\x*0.4)--(15.9,-0.2+2*\y+\x*0.4);
    }
}

\draw[blue, fill=blue] (10,-2.6) circle [radius=0.1];
\draw[red, fill=red] (10,4.6) circle [radius=0.1];

\draw[blue, thick] (9.9, -2.6) -- (7.1, -2.6);
\draw[blue, thick] (9.9, -2.6) -- (7.1, -2.2);
\draw[blue, thick] (9.9, -2.6) -- (7.1, -0.6);

\draw[red, thick] (9.9, 4.6) -- (7.1, 4.6);
\draw[red, thick] (9.9, 4.6) -- (7.1, 4.2);
\draw[red, thick] (9.9, 4.6) -- (7.1, 5);
\draw[red, thick] (9.9, 4.6) -- (7.1, 6.6);
\draw[red, thick] (9.9, 4.6) -- (7.1, 6.2);
\draw[red, thick] (9.9, 4.6) -- (7.1, 2.6);
\draw[red, thick] (9.9, 4.6) -- (7.1, 3);

\draw[green, very thick] (15.9, -2.6) -- (13.1, -2.6);
\draw[green, very thick] (15.9, -2.6) -- (13.1, -2.2);
\draw[green, very thick] (15.9, -2.6) -- (13.1, -0.6);
\draw[green, very thick] (15.9, -2.6) -- (13.1, -0.2);

\draw[green, very thick] (15.9, 4.6) -- (13.1, 4.6);
\draw[green, very thick] (15.9, 4.6) -- (13.1, 4.2);
\draw[green, very thick] (15.9, 4.6) -- (13.1, 5);
\draw[green, very thick] (15.9, 4.6) -- (13.1, 7);
\draw[green, very thick] (15.9, 4.6) -- (13.1, 6.6);
\draw[green, very thick] (15.9, 4.6) -- (13.1, 6.2);
\draw[green, very thick] (15.9, 4.6) -- (13.1, 2.2);
\draw[green, very thick] (15.9, 4.6) -- (13.1, 2.6);
\draw[green, very thick] (15.9, 4.6) -- (13.1, 3);

\draw[blue, fill=blue] (16,-2.6) circle [radius=0.1];
\draw[red, fill=red] (16,4.6) circle [radius=0.1];

\draw[thick] (0,-2)--(3,-2);
\draw[thick] (0,-1)--(3,-1);
\draw[thick] (1,-3)--(1,-0);
\draw[thick] (2,-3)--(2,-0);
\draw[thick] (0,-3)--(3,-3)--(3,0)--(0,0)--(0,-3)--(1,-3);

\draw[green, very thick] (0.5,-2.5)--(2.5,-2.5);
\draw[green, very thick] (0.5,-1.5)--(2.5,-1.5);
\draw[green, very thick] (0.5,-0.5)--(2.5,-0.5);
\draw[green, very thick] (0.5,-2.5)--(0.5,-0.5);
\draw[green, very thick] (1.5,-2.5)--(1.5,-0.5);
\draw[green, very thick] (2.5,-2.5)--(2.5,-0.5);

\foreach \x in {0,1,2}{
    \foreach \y in {0,1,2}{
        \draw[thick, fill=green] (0.2+\x,-2.7+\y) rectangle (0.8+\x,-2.3+\y);
    }
}

\draw (0.5,-2.5) node{\large $\omega_1$};
\draw (1.5,-2.5) node{\large $\omega_2$};
\draw (2.5,-2.5) node{\large $\omega_3$};
\draw (0.5,-1.5) node{\large $\omega_4$};
\draw (1.5,-1.5) node{\large $\omega_5$};
\draw (2.5,-1.5) node{\large $\omega_6$};
\draw (0.5,-0.5) node{\large $\omega_7$};
\draw (1.5,-0.5) node{\large $\omega_8$};
\draw (2.5,-0.5) node{\large $\omega_9$};

\draw (1.5,0.5) node{\large $\big<$$3\times 3$ convolutional kernel$\big>$};
\draw (8.5,7.8) node{\large $\big<$Sparse Layer$\big>$};
\draw (8.5,7.3) node{($C_\ell= 1$)};
\draw (8.5,-3.2) node{\large (\# of weights: 137)};
\draw (14.5,7.8) node{\large $\big<$Weight-Shared Sparse Layer$\big>$};
\draw (14.5,7.3) node{($3\times 3$ Conv)};
\draw (14.5,-3.2) node{\large (\# of weights: 9)};

\draw[very thin, red, fill=red!15] (7.35,6.25) rectangle (8.05,6.55);
\draw (7.7, 6.38) node{$\omega_{7,2}$};

\draw[very thin, red, fill=red!15] (7.35,5.65) rectangle (8.05,5.95);
\draw (7.7, 5.78) node{$\omega_{7,3}$};

\draw[very thin, red, fill=red!15] (7.35,4.85) rectangle (8.05,5.15);
\draw (7.7, 4.98) node{$\omega_{7,6}$};

\draw[very thin, red, fill=red!15] (7.35,4.45) rectangle (8.05,4.75);
\draw (7.7, 4.58) node{$\omega_{7,7}$};

\draw[very thin, red, fill=red!15] (7.35,4.05) rectangle (8.05,4.35);
\draw (7.7, 4.18) node{$\omega_{7,8}$};

\draw[very thin, red, fill=red!15] (7.3,3.25) rectangle (8.1,3.55);
\draw (7.7, 3.38) node{$\omega_{7,11}$};

\draw[very thin, red, fill=red!15] (7.3,2.65) rectangle (8.1,2.95);
\draw (7.7, 2.78) node{$\omega_{7,12}$};

\draw[very thin, blue, fill=blue!15] (7.25,-1.05) rectangle (8.15,-0.75);
\draw (7.7, -0.92) node{$\omega_{25,20}$};

\draw[very thin, blue, fill=blue!15] (7.25,-2.35) rectangle (8.15,-2.05);
\draw (7.7, -2.22) node{$\omega_{25,24}$};

\draw[very thin, blue, fill=blue!15] (7.25,-2.75) rectangle (8.15,-2.45);
\draw (7.7, -2.62) node{$\omega_{25,25}$};

\draw[very thin, green, fill=green!15] (13.45,6.55) rectangle (13.95,6.85);
\draw (13.7, 6.68) node{$\omega_{1}$};

\draw[very thin, green, fill=green!15] (13.45,6.05) rectangle (13.95,6.35);
\draw (13.7, 6.18) node{$\omega_{2}$};

\draw[very thin, green, fill=green!15] (13.45,5.65) rectangle (13.95,5.95);
\draw (13.7, 5.78) node{$\omega_{3}$};

\draw[very thin, green, fill=green!15] (13.45,4.85) rectangle (13.95,5.15);
\draw (13.7, 4.98) node{$\omega_{4}$};

\draw[very thin, green, fill=green!15] (13.45,4.45) rectangle (13.95,4.75);
\draw (13.7, 4.58) node{$\omega_{5}$};

\draw[very thin, green, fill=green!15] (13.45,4.05) rectangle (13.95,4.35);
\draw (13.7, 4.18) node{$\omega_{6}$};

\draw[very thin, green, fill=green!15] (13.45,3.25) rectangle (13.95,3.55);
\draw (13.7, 3.38) node{$\omega_{7}$};

\draw[very thin, green, fill=green!15] (13.45,2.85) rectangle (13.95,3.15);
\draw (13.7, 2.98) node{$\omega_{8}$};

\draw[very thin, green, fill=green!15] (13.45,2.35) rectangle (13.95,2.65);
\draw (13.7, 2.48) node{$\omega_{9}$};

\draw[very thin, green, fill=green!15] (13.45,-0.75) rectangle (13.95,-0.45);
\draw (13.7, -0.62) node{$\omega_{1}$};

\draw[very thin, green, fill=green!15] (13.45,-1.25) rectangle (13.95,-0.95);
\draw (13.7, -1.12) node{$\omega_{2}$};

\draw[very thin, green, fill=green!15] (13.45,-2.35) rectangle (13.95,-2.05);
\draw (13.7, -2.22) node{$\omega_{4}$};

\draw[very thin, green, fill=green!15] (13.45,-2.75) rectangle (13.95,-2.45);
\draw (13.7, -2.62) node{$\omega_{5}$};
\end{tikzpicture}  
    \caption{
    A Sparse FEONet layer uses finite-element support expansion to define local connectivity and assigns independent trainable weights to admissible node pairs.
    In contrast, a $3\times 3$ convolution induces a local sparse connectivity pattern with shared relative-offset weights.
    Although the convolutional stencil contains the one-step finite-element support pattern, the kernel has only 9 independent weights, compared with 137 in the sparse layer shown here.
    }
 
    \label{fig:relation_sparse}
\end{center}
\end{figure}
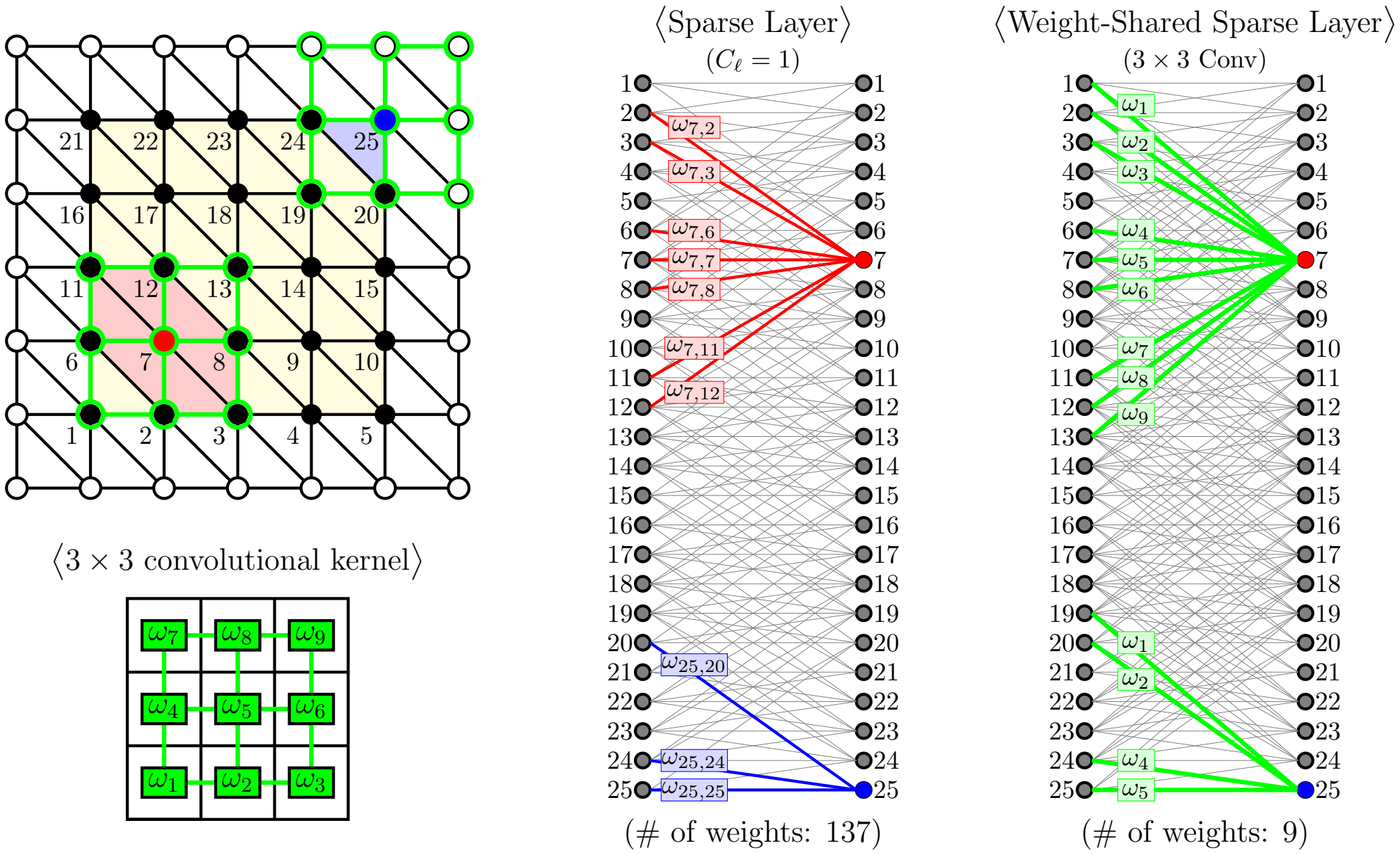

A convolutional layer can also be interpreted as a sparse neural network layer after vectorizing the image-like feature map.
With zero padding, a single $3\times 3$ convolutional kernel induces a local sparse connectivity pattern on the pixel grid.
This connectivity contains the one-step finite-element support pattern used in the case $C_\ell = 1$, although it may include a slightly larger local stencil.
However, unlike a Sparse FEONet layer, a convolutional layer shares its weights across spatial locations.
Thus, all node pairs with the same relative offset use the same kernel weight.
Figure~\ref{fig:relation_sparse} illustrates this difference.
The Sparse FEONet layer has independent weights for admissible node pairs, whereas the convolutional layer can be viewed as a weight-shared sparse layer induced by a $3\times 3$ convolutional kernel.

A single $3\times3$ kernel cannot assign independent weights to admissible node pairs with the same relative offset.
The proposed local convolutional block relaxes this restriction by using multiple hidden channels, repeated propagation cycles, channel mixing through standard and pointwise convolutions, and the final projection $1\times 1$ convolution.
In particular, the standard $3\times 3$ convolution performs channel mixing and also enlarges the local receptive field.
Hence, repeated propagation cycles have an effect similar to increasing the connectivity constant $C_\ell$ of Sparse FEONet.
After these propagation cycles, the projection $1\times 1$ convolution maps the latent multi-channel representation back to a one-channel feature map, so that the input and output dimensions of the block match those of a sparse layer.
In this sense, one local convolutional block can be structurally associated with one sparse layer.
For $C_\ell = 1$, the $3\times 3$ stencil contains the one-step finite-element support.
For larger $C_\ell$, repeated propagation cycles enlarge the receptive field and can cover the corresponding finite-element support expansion.

This observation motivates the theoretical analysis in the next section.
We show that, on a fixed structured grid, a local convolutional block with sufficiently many channels and sufficiently many propagation cycles can approximate the output of a Sparse FEONet layer.
For this layer-wise comparison, we consider the local block mapping through the final projection $1\times 1$ convolution but without the residual addition.
The residual connection is not needed for the approximation argument, but it is useful in the implemented architecture because it allows each block to learn a local update field and can improve gradient flow in stacked convolutional networks.
The result does not prescribe a practical channel count.
Instead, it explains why repeated local convolutional propagation has enough expressive power to reproduce finite-element-local sparse interactions under convolutional weight sharing.

\section{Theoretical Results} \label{sec:theory}

In this section, we provide a theoretical analysis for the proposed network architecture.
The analysis is based on the relation between the proposed local convolutional block and the sparse layer in Sparse FEONet.
As illustrated in the previous section, a Sparse FEONet layer connects only the nodes that belong to the finite-element support expansion determined by the connectivity constant $C_\ell$.
The case $C_\ell = 1$ corresponds to the one-step neighborhood induced by the finite element basis functions.
For larger values of $C_\ell$, repeated support expansion yields the corresponding neighborhoods.

Under the following assumption, the finite-element coefficient vector and load vector can be represented as two-dimensional feature maps, and local convolutional operations can be compared with finite-element local support interactions.
\begin{assumption} \label{thm_assumption}
    Throughout this section, we consider a fixed structured finite-element grid.
    The grid is not required to be uniform.
    Dirichlet boundary nodes are excluded from the network input and output arrays.
    After elimination of the Dirichlet degrees of freedom, we assume a one-to-one correspondence between the finite-element degrees of freedom and the pixels of a rectangular array that preserves their spatial order and local adjacency.
    The prescribed Dirichlet values are restored after prediction to reconstruct the finite element solution.
    We further assume that the one-step finite element support neighborhood of each node is contained in the $3\times 3$ convolutional stencil centered at the corresponding pixel.
    The local convolutional block is assumed to use zero padding and bias terms.
    The activation function is the SiLU activation $\sigma$, which is used both in Sparse FEONet and in the proposed convolutional architecture.
\end{assumption}

For the fixed grid, let $V_h = \{1, \dots, N_h\}$ be the index set of finite-element degrees of freedom.
For an $N_x \times N_y$ pixel array, we have $N_h = N_x N_y$.
For a fixed connectivity constant $C_\ell$, let $W_{C_\ell} \in \mathbb{R}^{N_h\times N_h}$ denote an arbitrary Sparse FEONet weight matrix whose sparsity pattern is determined by the finite-element support expansion rule in~\cite{ko2026sparse}.
We also let $\boldsymbol{\beta} \in \mathbb{R}^{N_h}$ denote an arbitrary bias vector.
The pre-activation affine output of the corresponding Sparse FEONet layer is defined by
\begin{equation}\label{FEONet_layer}
    S(\boldsymbol{x}; W_{C_\ell}, \boldsymbol{\beta})  = W_{C_\ell}\boldsymbol{x} + \boldsymbol{\beta}.
\end{equation}
Equivalently, for each node $i \in V_h$, we have
$$(S(\boldsymbol{x}; W_{C_\ell}, \boldsymbol{\beta}))_i = \sum_{j \in \mathcal{N}_{C_\ell}^{\mathrm{FE}}(i)} w_{ij} x_j + \beta_i, \qquad i \in V_h,$$
where $w_{ij} = (W_{C_\ell})_{ij}$, $\beta_i$ is the $i$-th component of $\boldsymbol{\beta}$, and $\mathcal{N}_{C_\ell}^{\mathrm{FE}}(i)$ denotes the set of nodes connected to node $i$ by the Sparse FEONet rule with the connectivity constant $C_\ell$.

Let $G_\theta$ denote the mapping represented by the proposed local convolutional block up to its final projection $1\times 1$ convolution, but without the residual addition.
The goal of this section is to establish the following layer-wise approximation statement:
$$\forall W_{C_\ell},\ \forall \boldsymbol{\beta}, \ \forall \epsilon > 0, \ \exists \theta \quad \textrm{such that}\quad \sup_{\boldsymbol{x}\in K} \|G_\theta(\boldsymbol{x}) - \sigma(S(\boldsymbol{x}; W_{C_\ell}, \boldsymbol{\beta}))\|_\infty < \epsilon,$$
for any compact set $K \subset \mathbb{R}^{N_h}$.
Here, the number of channels and the number of propagation cycles in the local convolutional block may depend on $C_\ell$, $W_{C_\ell}$, $\boldsymbol{\beta}$, $K$, and $\epsilon$.

\begin{lemma}[Connectivity inclusion]\label{lem:connectivity}
    Under Assumption~\ref{thm_assumption}, let $V_h$ be the index set of the finite-element degrees of freedom.
    For each $i\in V_h$, let $\mathcal{N}_m^{\mathrm{FE}}(i)$ and $\mathcal{N}_m^{\mathrm{conv}}(i)$ denote the $m$-level neighborhood generated by the connectivity rule used in Sparse FEONet and the receptive field generated by $m$ repeated $3\times 3$ local convolution expansion steps, respectively.
    Then, for every $m \ge 1$ and every node $i\in V_h$,
    \begin{equation}\label{connectivity_inclusion}
        \mathcal{N}_m^{\mathrm{FE}}(i) \subset \mathcal{N}_m^{\mathrm{conv}}(i).
    \end{equation}
\end{lemma}
\begin{proof}
    For $m = 1$, Assumption~\ref{thm_assumption} gives
    $$\mathcal{N}_1^{\mathrm{FE}}(i) \subset \mathcal{N}_1^{\mathrm{conv}}(i),$$
    for all $i \in V_h$.
    Suppose that the inclusion holds for some $m \ge 1$ and for every node $i\in V_h$.
    Take any node $j \in \mathcal{N}^{\textrm{FE}}_{m+1}(i)$.
    By the recursive definition of the finite-element support expansion, there exists a node $k \in \mathcal{N}^{\textrm{FE}}_{m}(i)$ such that $j \in \mathcal{N}^{\textrm{FE}}_{1}(k)$.
    The induction hypothesis and the one-step inclusion imply $k\in \mathcal{N}_m^{\textrm{conv}}(i)$ and $j \in \mathcal{N}_{1}^{\textrm{conv}}(k)$.
    The recursive definition of the convolutional receptive field therefore gives $j \in \mathcal{N}_{m+1}^{\textrm{conv}}(i)$.
    This proves the inclusion by induction.
\end{proof}

For a hidden feature tensor, we define the channel-difference map by
$$(\mathrm{ChDiff}_m H)_{i,j,k} = H_{i,j,2k-1} - H_{i,j,2k}, \quad k = 1, \dots, m,$$
where $H \in \mathbb{R}^{N_x \times N_y \times C}$ and $C \ge 2 m$.
Any remaining channels are ignored by this map.
This map describes the channel representation and does not introduce an additional network layer.

The following lemma adapts the local linearization argument of \cite{Hwang2026} to the prescribed propagation cycle.

\begin{lemma}[Propagation cycle approximation] \label{lem:propagation_cycle}
    Let $\mathcal{A}: \mathbb{R}^{N_x \times N_y \times m} \to \mathbb{R}^{N_x \times N_y \times n}$ be an affine convolution with a $3 \times 3$ kernel, stride one, zero padding, and a spatially shared bias for each output channel.
    This map does not include an activation function.
    Define
    $$\Phi(v)_k = \tau_k((\mathcal{A}v)_k), \quad v\in \mathbb{R}^{N_x\times N_y \times m}, \quad k = 1, \dots, n,$$
    where each channel function acts pointwise and it is either the identity or the SiLU activation: $\tau_k \in \{\mathrm{id},\ \sigma\}.$
    If $C \ge 2\max\{m, n\}$, then for every compact set $K\subset \mathbb{R}^{N_x \times N_y \times C}$ and every $\epsilon > 0$, there exists a propagation cycle $\mathcal{C}_t$ defined in \eqref{eq:propagation_cycle} such that
    $$\sup_{H\in K} \|\mathrm{ChDiff}_n \mathcal{C}_t(H) - \Phi(\mathrm{ChDiff}_m H) \|_\infty < \epsilon.$$
\end{lemma}
\begin{proof}
The SiLU function $\sigma(x) = x / (1+e^{-x})$ satisfies
$$\sigma(s) - \sigma(-s) = s, \qquad \frac{2}{\rho}\sigma(\rho s) \to s \ \mathrm{as} \ \rho \to 0^+,$$
where the convergence is uniform on bounded intervals.
Set $v = \mathrm{ChDiff}_m H$ and $u = \mathcal{A}v$.
The standard convolution can absorb the channel differences into its weights and use opposite weights and biases for each output pair.
After the SiLU activation, its paired outputs are
$$q_k^+ = \sigma(u_k), \quad q_k^- = \sigma(-u_k).$$
Now we choose each depthwise kernel to have center coefficient $\rho > 0$ with all other coefficients and biases equal to zero.
Then its outputs are
$$d_k^{\pm} = \sigma(\rho q_{k}^{\pm}).$$
Finally, we choose the weights of the pointwise convolution so that its outputs are
$$h_k^{\pm} = \sigma(\pm a_{\rho, k}),$$
where
$$a_{\rho, k} = \left\{\begin{array}{rl} \displaystyle \frac{2}{\rho}(d_k^+ - d_k^-), & \quad \tau_k = \mathrm{id}, \\ \displaystyle \frac{2}{\rho} d_k^+, & \quad \tau_k = \sigma. \end{array}\right.$$
The channel-difference map therefore gives
$$(\mathrm{ChDiff}_n \mathcal{C}_t(H))_k = h_k^+ - h_k^- = a_{\rho, k}.$$
Compactness of the input set ensures that the features before the depthwise convolution are uniformly bounded.
Hence,
$$a_{\rho, k} \to \tau_k(u_k)$$
uniformly over the input set and all spatial locations.
A sufficiently small positive center coefficient gives the required estimate.
Unused channels may be set to zero.
This concludes the proof.
\end{proof}

The same construction applies to the first propagation cycle with a single-channel input $\boldsymbol{v}$.
In this case, the standard convolution can directly produce $\mathcal{A}\boldsymbol{v}$ and $-\mathcal{A}\boldsymbol{v}$ before activation.

In the following, we use the pointwise subnetwork to denote a part of the local convolutional block in which the $3\times 3$ convolutional kernels are chosen to have only the center coefficient nonzero.
The depthwise $3\times 3$ convolutional kernels are chosen in the same way.
Hence, these $3\times 3$ convolutional layers do not mix information between different spatial locations.
The remaining $1\times 1$ pointwise convolutions mix only the channel variables at the same node, and the SiLU activation acts componentwise.
Therefore, this part of the local convolutional block acts as the same finite-dimensional SiLU neural network at each node.

\begin{lemma}[Positional mask generation]\label{lem:positional_mask}
    Under Assumption~\ref{thm_assumption}, for every $\eta > 0$, there exists a local convolutional block with sufficiently many channels and propagation cycles such that its hidden representation before the final projection contains input-independent channel pairs that satisfy
    $$M_p:= M_p^+ - M_p^-, \qquad \max_{i, p \in V_h} |M_p(i) - \chi_p(i)| < \eta,$$
    where
    $$\chi_p(i) = \left\{\begin{array}{ll}1, & \quad i = p, \\ 0, & \quad i \neq p.\end{array}\right.$$
\end{lemma}
\begin{proof}
    Since bias terms are available, the block can first generate an input-independent constant feature map
    \begin{equation}\label{constant_feature_map}
        \boldsymbol{1}(i) = 1, \qquad i \in V_h.
    \end{equation}
    Let the horizontal and vertical one-pixel shift operators with zero padding be $T_x$ and $T_y$, respectively.
    These operators take values from the left and upper neighboring pixels and can be realized by $3\times 3$ convolutions.
    Thus,
    $$C_1 = \boldsymbol{1} - T_x\boldsymbol{1}, \qquad R_1 = \boldsymbol{1} - T_y\boldsymbol{1}$$
    are the first-column and first-row masks.
    Repeated shifts generate all column and row masks:
    \begin{align*}
        C_b &= T^{b-1}_x C_1, \qquad b = 1, \dots, N_y, \\
        R_a &= T^{a-1}_y R_1, \qquad a = 1, \dots, N_x.
    \end{align*}
    For each node, the desired positional mask is therefore
    $$\chi_{p} = R_a \circ C_b, \qquad p = (a,b).$$
    By Lemma~\ref{lem:propagation_cycle}, propagation cycles can approximate these shift and difference operations in the channel-difference representation.
    The identity case of the same lemma also preserves previously constructed features to arbitrary accuracy.

    The ideal row and column masks take values zero and one.
    Since SiLU networks can uniformly approximate continuous functions on compact sets \cite{Leshino1993}, a pointwise subnetwork can approximate multiplication on a compact neighborhood of the unit square.
    By Lemma~\ref{lem:propagation_cycle} with center-only kernels, propagation cycles can approximate each layer of this subnetwork in the channel-difference representation.

    Only finitely many operations are required.
    Therefore, uniform continuity on compact neighborhoods allows the intermediate errors to be chosen sufficiently small so that
    $$\max_{i, p \in V_h} |M_p(i) - \chi_p(i)| < \eta.$$
    A sufficiently large number of channels allows all masks to be approximated simultaneously by separate channel pairs.
    This completes the proof.
\end{proof}

The layer-wise approximation theorem below uses the preceding lemmas as follows.
Lemma~\ref{lem:connectivity} guarantees that the local convolutional block can access all local input values used by a Sparse FEONet layer with connectivity constant $C_\ell$.
Lemma~\ref{lem:positional_mask} allows the block to distinguish individual output nodes through hidden mask channels.
These masks are combined with the shifted input features by a pointwise subnetwork.
The final projection $1\times 1$ convolution then combines the resulting channels into a single feature map that approximates the output of the corresponding Sparse FEONet layer.
Thus, one local convolutional block can reproduce one Sparse FEONet layer on a fixed grid up to arbitrary accuracy.

\begin{theorem}[Layer-wise approximation] \label{thm:layer_approximation}
    Under Assumption~\ref{thm_assumption}, let $S(\boldsymbol{x}; W_{C_\ell}, \boldsymbol{\beta})$ be an arbitrary $C_\ell$-sparse affine layer defined in \eqref{FEONet_layer}.
    Let $G_\theta$ denote the mapping represented by one local convolutional block up to its final projection $1\times 1$ convolution, but without the residual addition.
    Then, for any compact set $K \subset \mathbb{R}^{N_h}$ and any $\epsilon > 0$, there exists a local convolutional block $G_\theta$, with sufficiently many channels and sufficiently many propagation cycles, such that
    \begin{equation}\label{layer-wise_approximation}
        \sup_{\boldsymbol{x}\in K} \|G_\theta(\boldsymbol{x}) - \sigma(S(\boldsymbol{x}; W_{C_\ell}, \boldsymbol{\beta}))\|_\infty < \epsilon.
    \end{equation}
\end{theorem}
\begin{proof}
    By Lemma~\ref{lem:connectivity}, the $C_\ell$-expanded finite-element neighborhood of each node is contained in the receptive field produced by sufficiently many $3\times 3$ local convolutional expansion steps.
    Hence, for every node $i \in V_h$ and every node $j \in \mathcal{N}_{C_\ell}^{\textrm{FE}}(i)$, the value $x_j$ can be transported to the feature location associated with node $i$.
    Therefore, the local convolutional block can construct all shifted local feature maps required by the Sparse FEONet layer.

    Let $Q_{C_\ell}$ be a finite set of convolutional offsets that includes all offsets required by the $C_\ell$-expanded finite-element neighborhoods.
    For notational simplicity, we write $i+r$ for the index of the degree of freedom associated with the pixel at offset $r$ from pixel $i$.
    For each $r\in Q_{C_\ell}$, we write the corresponding shifted local feature as
    $$X_r(i) = x_{i+r}.$$
    If $i+r$ is outside $V_h$, the value is treated as zero, which is consistent with zero padding.
    Also, if $i+r \notin \mathcal{N}_{C_\ell}^{\textrm{FE}}(i)$, we set $w_{i,i+r} = 0$.
    By Lemma~\ref{lem:positional_mask}, the block can construct node-wise masks $\{\chi_p\}_{p\in V_h}$ to arbitrary accuracy as represented features before the final projection $1\times 1$ convolution.
    We use separate groups of hidden channels: one group transports shifted input-dependent features, another group generates input-independent positional masks, and a third group stores products of these two feature types.
    Since the number of channels is allowed to be sufficiently large, these constructions can be carried out simultaneously.

    The compactness of the input set implies that all shifted input features are uniformly bounded.
    Therefore, Lemmas~\ref{lem:propagation_cycle} and \ref{lem:positional_mask} yield uniform approximations of the required product and mask features through finitely many propagation cycles.
    Thus for any $\delta_1 > 0$, the local convolutional block can produce channel pairs whose represented features
    $$Z_{p,r}(i) := Z_{p,r}^+(i) - Z_{p,r}^-(i), \quad M_p(i) := M_p^+(i) - M_p^-(i)$$
    satisfy
    \begin{equation}\label{eq:estimate_Z}
        |Z_{p,r}(i) - \chi_p(i) X_r(i)| < \delta_1
    \end{equation}
    and
    \begin{equation}\label{eq:estimate_M}
        |M_p(i) - \chi_p(i)| < \delta_1,
    \end{equation}
    for all $i, p \in V_h$, all $r \in Q_{C_\ell}$, and all $\boldsymbol{x} \in K$.

    At each spatial node $i$, consider the vector of represented features consisting of the position-specific product features and mask features,
    $$Y(i,\boldsymbol{x}) = (Z_{p,r}(i), M_p(i))_{p\in V_h, \ r\in Q_{C_\ell}}.$$
    Since $K$ is compact and the number of channels is finite, all such vectors lie in a compact subset of a finite-dimensional vector space.
    Define the continuous function
    \begin{equation} \label{eq:continuous_F}
        F(Y) = \sigma\left(\sum_{p\in V_h} \sum_{r\in Q_{C_\ell}} w_{p, p+r} Y_{p,r} + \sum_{p\in V_h} \beta_p Y_p\right),
    \end{equation}
    where $Y_{p,r}$ denotes the component corresponding to $Z_{p,r}$ and $Y_p$ denotes the component corresponding to $M_p$.

    Since the map in \eqref{eq:continuous_F} is a pointwise affine map followed by SiLU, Lemma~\ref{lem:propagation_cycle} with center-only kernels yields a channel pair whose difference approximates this map uniformly on the compact feature set.
    The final projection takes this channel difference.
    Hence, for any $\delta_2 > 0$, the propagation cycle and the final projection can be chosen so that
    \begin{equation}\label{eq:estimate_FY}
        |G_\theta(\boldsymbol{x})_i - F(Y(i,\boldsymbol{x}))| < \delta_2,
    \end{equation}
    for all $i\in V_h$ and all $\boldsymbol{x}\in K$.

    Let $Y^*(i,\boldsymbol{x}) = (\chi_p(i) X_r(i), \chi_p(i))_{p\in V_h,\ r\in Q_{C_\ell}}$ be the ideal channel vector. By the definition of $\chi_p$, only the term $p = i$ remains in the corresponding affine combination. Thus,
    $$\sum_{p\in V_h} \sum_{r\in Q_{C_\ell}} w_{p, p+r} \chi_p(i) X_r(i) + \sum_{p\in V_h} \beta_p \chi_p(i) = \sum_{r\in Q_{C_\ell}} w_{i, i+r} x_{i+r} + \beta_i.$$
    Since $w_{i, i+r} = 0$ whenever $i+r \notin \mathcal{N}_{C_\ell}^{\textrm{FE}}(i)$, we obtain
    $$\sum_{r\in Q_{C_\ell}} w_{i, i+r} x_{i+r} + \beta_i = \sum_{j\in \mathcal{N}_{C_\ell}^{\textrm{FE}}(i)} w_{ij} x_j + \beta_i =(S(\boldsymbol{x}; W_{C_\ell}, \boldsymbol{\beta}))_i.$$
    By the above equations and \eqref{eq:continuous_F}, we have
    $$F(Y^*(i,\boldsymbol{x})) = \sigma((S(\boldsymbol{x}; W_{C_\ell}, \boldsymbol{\beta}))_i).$$

    It remains to estimate the difference between the actual output and the above ideal expression. By the triangle inequality and \eqref{eq:estimate_FY}, we have
    \begin{equation}\label{eq:estimate_FYs}
        |G_\theta(\boldsymbol{x})_i - F(Y^*(i,\boldsymbol{x}))|  \le \delta_2 + |F(Y(i,\boldsymbol{x})) - F(Y^*(i,\boldsymbol{x}))|.
    \end{equation}
    Let $L_\sigma$ be a Lipschitz constant of $\sigma$ on the relevant interval.
    By \eqref{eq:estimate_Z} and \eqref{eq:estimate_M}, we have
    \begin{align*}
        & |F(Y(i,\boldsymbol{x})) - F(Y^*(i,\boldsymbol{x}))| \\
        &\qquad \le L_\sigma \left(\sum_{p\in V_h} \sum_{r\in Q_{C_\ell}} |w_{p, p+r}| |Z_{p,r}(i) -\chi_p(i) X_r(i)| + \sum_{p\in V_h} |\beta_p| |M_p(i) - \chi_p(i)|\right) \\
        &\qquad \le L_\sigma \delta_1\left(\sum_{p\in V_h} \sum_{r\in Q_{C_\ell}} |w_{p, p+r}| + \sum_{p\in V_h} |\beta_p| \right).
    \end{align*}
    Since the grid is fixed and $Q_{C_\ell}$ is finite, the coefficient sum is finite.
    For sufficiently small $\delta_1, \delta_2 > 0$, \eqref{eq:estimate_FYs} and the preceding bound imply
    $$|G_\theta(\boldsymbol{x})_i - F(Y^*(i,\boldsymbol{x}))| < \epsilon.$$
    Taking the maximum over $i\in V_h$, we obtain \eqref{layer-wise_approximation}.
    This completes the proof.
\end{proof}

\begin{remark}[Output layer] \label{remark_output}
We now consider a sparse affine output layer without activation, as in the proof of Theorem 4.15 of \cite{ko2026sparse}.
We replace $\sigma$ in \eqref{eq:continuous_F} with the identity map.
Since this map is Lipschitz continuous with the Lipschitz constant of 1, the proof of Theorem~\ref{thm:layer_approximation} applies directly and gives
$$\sup_{\boldsymbol{x}\in K} \|G_\theta(\boldsymbol{x}) - S(\boldsymbol{x}; W_{C_\ell}, \boldsymbol{\beta})\|_\infty < \epsilon.$$
In this case, the final projection $1\times 1$ convolution directly acts as the linear readout that combines the position-specific hidden channels into the sparse affine output.
\end{remark}

We now combine the layer-wise result in Theorem~\ref{thm:layer_approximation} with the universal approximation theorem for Sparse FEONet.
Let $GL_N(\mathbb{R})$ denote the group of all invertible $N\times N$ real matrices.
For the following corollary, we further assume that the finite element support graph is connected after elimination of the Dirichlet degrees of freedom. The SiLU activation is smooth and satisfies $\sigma'(0) = 1/2$.
Therefore, by Theorem 4.15 of \cite{ko2026sparse}, for every invertible linear map $M\in GL_{N_h}(\mathbb{R})$, every nonempty compact set $K\subset \mathbb{R}^{N_h}$, and every $\epsilon > 0$, there exists a finite-depth sparse network $\mathcal{S}$ such that
\begin{equation}\label{uat_sparse}
    \sup_{\boldsymbol{x}\in K} \|\mathcal{S}(\boldsymbol{x}) - M\boldsymbol{x}\|_\infty < \epsilon.
\end{equation}
By Theorem~\ref{thm:layer_approximation} and Remark~\ref{remark_output}, we can replace each layer of $\mathcal{S}$ with a local convolutional block.
Since $\mathcal{S}$ has finite depth, the replacement errors can be chosen sufficiently small on the compact intermediate feature sets.
This yields the following universal approximation result for the proposed convolutional architecture.

\begin{corollary}[Universal approximation property] \label{thm:universal_approximation}
    Under Assumption~\ref{thm_assumption}, suppose that the universal approximation theorem for Sparse FEONet holds for the activation $\sigma$.
    Then, for every $M \in GL_{N_h}(\mathbb{R})$, every compact set $K \subset \mathbb{R}^{N_h}$, and every $\epsilon > 0$, there exists a finite composition of local convolutional block mappings, without the residual addition, such that the resulting operator network $\mathcal{F}_\theta$ satisfies
    $$\sup_{\boldsymbol{x}\in K} \|\mathcal{F}_\theta(\boldsymbol{x}) - M\boldsymbol{x}\|_\infty < \epsilon.$$
    The number of blocks, hidden channels, and propagation cycles may depend on $M$, $K$, $C_\ell$, and $\epsilon$.
\end{corollary}

\begin{proof}
    By \eqref{uat_sparse}, there exists a finite-depth Sparse FEONet $\mathcal{S}$ such that
    $$\sup_{\boldsymbol{x}\in K} \|\mathcal{S}(\boldsymbol{x}) - M\boldsymbol{x}\|_\infty < \frac{\epsilon}{2}.$$
    Theorem~\ref{thm:layer_approximation} applies to the hidden layers of $\mathcal{S}$, and Remark~\ref{remark_output} applies to its affine output layer.
    Since the Sparse FEONet has finite depth and each layer is continuous, the image of the compact input set through each intermediate layer is compact.
    Hence, each layer can be uniformly approximated on the corresponding compact neighborhoods of the intermediate feature sets by a local convolutional block.
    Then, the layer-wise approximation errors can be chosen sufficiently small so that the resulting convolutional network $\mathcal{F}_\theta$ satisfies
    $$\sup_{\boldsymbol{x}\in K} \|\mathcal{F}_\theta(\boldsymbol{x}) - \mathcal{S}(\boldsymbol{x})\|_\infty < \frac{\epsilon}{2}.$$
    Therefore,
    $$\sup_{\boldsymbol{x}\in K} \|\mathcal{F}_\theta(\boldsymbol{x}) - M\boldsymbol{x}\|_\infty \le \sup_{\boldsymbol{x}\in K} \|\mathcal{F}_\theta(\boldsymbol{x}) - \mathcal{S}(\boldsymbol{x})\|_\infty + \sup_{\boldsymbol{x}\in K} \|\mathcal{S}(\boldsymbol{x}) - M\boldsymbol{x}\|_\infty < \epsilon.$$
    This completes the proof.
\end{proof}

\begin{remark}[Residual addition]
Theorem~\ref{thm:layer_approximation} and Corollary~\ref{thm:universal_approximation} omit residual addition because each local block approximates a single Sparse FEONet layer.
The residual addition is not required for the approximation mechanism.
In the implemented architecture, it allows each block to learn a local update field and can improve gradient flow in stacked convolutional networks.
The same approximation idea can be adapted to the residual form, where the branch network before residual addition approximates the desired layer output minus the input field on the compact set.
The identity case of Lemma~\ref{lem:propagation_cycle} allows the input to be retained in an additional channel pair to arbitrary accuracy.
The final projection subtracts this represented input from the approximated layer output, and the residual addition yields the desired approximation.
\end{remark}

We now establish a stability estimate for the proposed convolutional architecture relative to a reference Sparse FEONet $\mathcal{S}$.
Suppose that the reference network satisfies
\begin{equation} \label{FEONet_stability}
    \|\mathcal{S}(\boldsymbol{x}) - \mathcal{S}(\hat{\boldsymbol{x}})\|_2 \le C_s \|\boldsymbol{x} - \hat{\boldsymbol{x}}\|_2, \quad \boldsymbol{x}, \hat{\boldsymbol{x}} \in K,
\end{equation}
where $K$ is a compact subset of the coefficient space and the norm is the Euclidean vector norm.
For a fixed network depth and connectivity parameter, the stability constant can be chosen independently of the grid size if the weight magnitudes are uniformly bounded \cite{ko2026sparse}.
The following proposition assumes uniform approximation of this reference network and provides a perturbation bound with an additive approximation error.

\begin{proposition}[Stability relative to a reference network]
    Under Assumption~\ref{thm_assumption}, let $\mathcal{S}$ be a Sparse FEONet satisfying the stability estimate \eqref{FEONet_stability} on a compact set $K$.
    Suppose that a convolutional network $\mathcal{F}_\theta$, constructed from local convolutional blocks, satisfies
    $$\sup_{\boldsymbol{x}\in K} \|\mathcal{F}_\theta(\boldsymbol{x}) - \mathcal{S}(\boldsymbol{x})\|_2 \le \eta, \qquad \eta \ge 0.$$
    Then, for all $\boldsymbol{x},\ \hat{\boldsymbol{x}} \in K$,
    $$\|\mathcal{F}_\theta(\boldsymbol{x}) - \mathcal{F}_\theta(\hat{\boldsymbol{x}})\|_2 \le C_s\|\boldsymbol{x} - \hat{\boldsymbol{x}}\|_2 + 2\eta.$$
\end{proposition}

\begin{proof}
    For any $\boldsymbol{x},\ \hat{\boldsymbol{x}} \in K$, the triangle inequality gives
    \begin{align*}
        \|\mathcal{F}_\theta(\boldsymbol{x}) - \mathcal{F}_\theta(\hat{\boldsymbol{x}})\|_2 &\le \|\mathcal{F}_\theta(\boldsymbol{x}) - \mathcal{S}(\boldsymbol{x})\|_2 + \|\mathcal{S}(\boldsymbol{x}) - \mathcal{S}(\hat{\boldsymbol{x}})\|_2 + \|\mathcal{S}(\hat{\boldsymbol{x}}) - \mathcal{F}_\theta(\hat{\boldsymbol{x}})\|_2 \\
        &\le \eta + C_s\|\boldsymbol{x} - \hat{\boldsymbol{x}}\|_2 + \eta.
    \end{align*}
    This completes the proof.
\end{proof}

\section{Parameter Efficiency and Transfer across Mesh Levels}\label{sec:parameter_efficiency_transfer}

The proposed architecture separates the trainable parameterization from the spatial resolution.
In Sparse FEONet, each trainable weight is associated with an admissible pair of finite-element nodes.
Mesh refinement changes the number of nodes and their connectivity, so the dimensions and sparsity pattern of the weight matrices also change.
In contrast, the parameters of the proposed architecture are associated with convolutional kernels and channel transformations rather than with individual spatial locations.
A local convolutional block can therefore process image-based finite-element input at different spatial resolutions without a change in its structure.

For the parameter count below, we consider the two-dimensional convolutional backbone with one input channel and one output channel.
This count excludes the DeepONet-specific readout and trunk networks.
Each local block can have its own hidden-channel width and number of propagation cycles, denoted by $(C^{[\ell]},N_c^{[\ell]})$.
For a local convolutional block with hidden-channel width $C$ and $N_c$ propagation cycles, the number of trainable parameters, including biases, is
\begin{equation}
\label{eq:block_parameter_count}
P_{\mathrm{block}}(C,N_c)
=
(10N_c-9)C^2+(12N_c+10)C+1.
\end{equation}
The first propagation cycle contributes $C^2 + 21C$ parameters, each subsequent cycle contributes $10 C^2 + 12 C$, and the final projection contributes $C+1$.

Therefore, for a network with block-dependent configurations $\{(C^{[\ell]},N_c^{[\ell]})\}_{\ell=1}^{N_b}$, the total parameter count for the proposed backbone is
\begin{equation}\label{eq:network_parameter_count}
P_{\mathrm{net}}
=
\sum_{\ell=1}^{N_b}
P_{\mathrm{block}}
\left(C^{[\ell]},N_c^{[\ell]}\right).
\end{equation}
For a fixed sequence of block configurations, this count is independent of the spatial dimensions $N_x$ and $N_y$.
The parameter count may increase across mesh levels if additional blocks, wider hidden representations, or more propagation cycles are used.
Such an increase is a model-design choice rather than a direct consequence of the larger number of pixels.
This resolution independence applies to the parameter count.
Computational cost and activation memory can still increase with image size.

\begin{figure}[t]
    \centering
    \includegraphics[width=\textwidth]{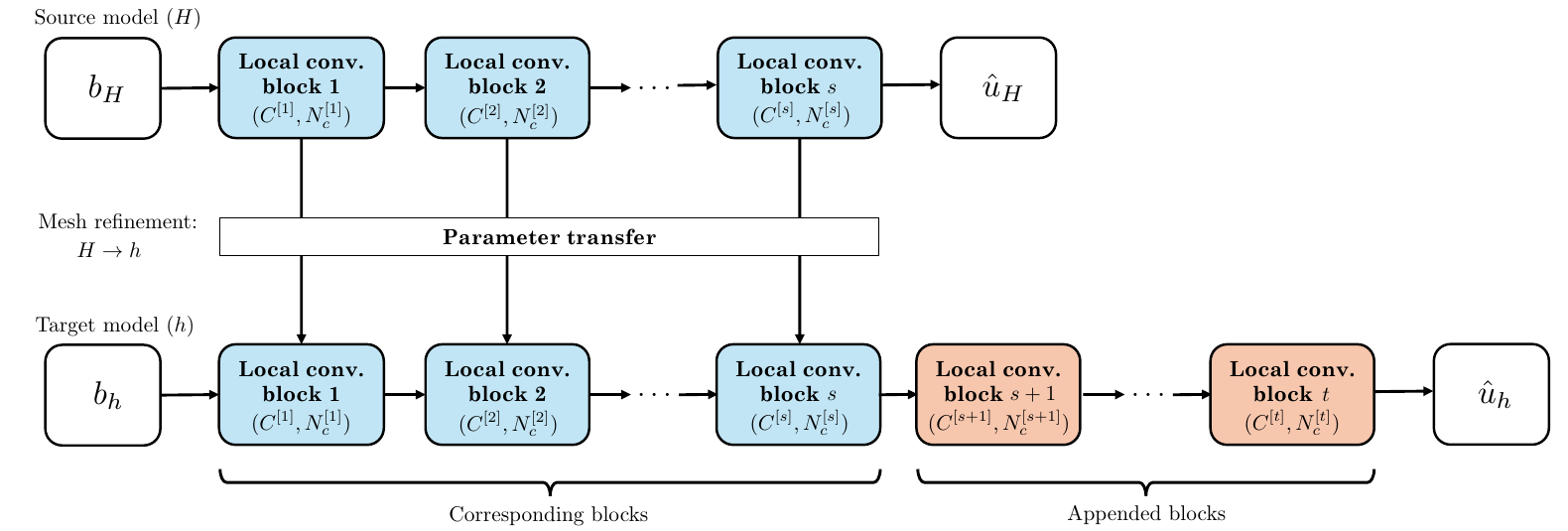}
    \caption{Parameter transfer across mesh levels.
    Learned parameters are copied directly from corresponding source blocks to their target counterparts.
    Additional target blocks beyond the source depth are appended and initialized separately.}
    \label{fig:parameter_transfer_construction}
\end{figure}

The same structural property permits direct transfer of the convolutional backbone parameters across mesh levels.
We refer to the pretrained model on the coarse mesh as the source model and the model on the fine mesh as the target model.
Let $H$ and $h$, with $h < H$, denote the source and target mesh sizes, respectively.
Figure~\ref{fig:parameter_transfer_construction} illustrates the construction for a source network with $s$ blocks and a target network with $t \ge s$ blocks.
Source and target blocks with the same index and configuration are called \emph{corresponding blocks}.
If $\theta^{[\ell]}_H$ and $\theta^{[\ell]}_h$ denote their parameters, respectively, the transfer is defined by
$$\theta^{[\ell]}_h \leftarrow \theta^{[\ell]}_H, \quad \ell = 1, \dots, s,$$
under the configuration-matching condition $(C^{[\ell]}_h,N_{c, h}^{[\ell]}) = (C^{[\ell]}_H,N_{c, H}^{[\ell]})$.
The remaining target blocks, with indices $s+1, \dots, t$, are called \emph{appended blocks}.
These blocks provide additional model capacity and are initialized separately, as specified in the numerical experiments.
Since every block has a one-channel input and a one-channel output, appended blocks may use different hidden channel widths and numbers of propagation cycles without a change in the interface between blocks.

This construction enables model reuse through transfer-based initialization.
The transferred parameters provide the initialization for the target network, which is then fine-tuned on the target mesh.
This procedure reuses the learned convolutional parameters to reduce the training cost on the refined mesh.
In Section~\ref{sec:model_problem_transfer}, we compare the fine-tuned target models with baseline models trained from scratch on the same target mesh.

\section{Numerical Experiments}\label{sec:numerical_exp}

In this section, we present numerical experiments for the proposed convolutional operator network.
Unless otherwise stated, the proposed models are trained without paired input-output data by minimizing finite element residual losses.
For the applicability of the proposed backbone across learning frameworks, Section~\ref{sec:backbone} evaluates backbone replacement in supervised DeepONet, energy-based NeuFENet, and residual-based FE-CON.
We also consider supervised FE coefficient learning in that subsection.
Further experiments compare the proposed model with existing methods, assess performance on additional benchmark problems, examine parameter transfer across grid resolutions, and extend the proposed architecture to a three-dimensional problem.

For FE-based methods, we define the resolution parameter $M$ as follows. 
When U-Net is used as the backbone for FE-CON, NeuFENet, or supervised FE coefficient learning, $M$ denotes the number of grid points in each coordinate direction.
Otherwise, it denotes the number of subdivisions in each direction.
The U-Net implementation uses powers of two for the image-grid size to accommodate its pooling operation.
The corresponding mesh sizes are
$$h = \left\{\begin{array}{rl}
         1/(M-1), & \quad \text{for models with a U-Net backbone,} \\
         1/M, & \quad \text{otherwise.} 
    \end{array}\right.$$
At each resolution, the same backbone configuration is used across the two-dimensional problems,
\begin{equation*}
    (N_b,C,N_c) = \left\{\begin{array}{rl}
         (4,10,3), & \quad M = 16, \\
         (8,12,3), & \quad M = 32, \\
         (20,12,3), & \quad M = 64, \\
         (28,12,4), & \quad M = 128. 
    \end{array}\right.
\end{equation*}
Appendix~\ref{app:propagation_cycle_ablation} compares four propagation-cycle configurations and reports parameter counts and validation errors for the architectures considered at each resolution.

For the residual-based experiments, the network input is the assembled finite element load vector, and the output consists of the nodal coefficients after elimination of the degrees of freedom on the Dirichlet boundary.
Dirichlet boundary conditions are imposed exactly through the treatment described in \cite{jung2026numerically}.

For each problem, we use a fixed training set of $3{,}000$ samples and an independent test set of $1{,}000$ samples.
The test set is used neither for training nor for model selection.
Unless otherwise stated, the source term $f$ and the boundary data are sampled independently from randomized smooth sinusoidal functions of the form
\begin{equation}\label{eq:sinusoidal_samples}
    \phi(x,y)=a_1\sin(b_1 x+b_2 y)+a_2\cos(b_3 x+b_4 y),
\end{equation}
where all six coefficients are sampled independently from the uniform distribution on $[0,5]$.
This choice follows the setup used in~\cite{MR4888707,jung2026numerically}.

The accuracy of the models is evaluated by the mean relative $H^1$ error (Rel. $H^1$) over the test samples.
The relative error for each sample is defined as
\begin{align*}
\textrm{Rel}_{H^1}(v)
&:=
\frac{\|u_h^* - v\|_{H^1(\Omega)}}
{\|u_h^*\|_{H^1(\Omega)}}.
\end{align*}
Unless otherwise stated, the reference solution $u_h^*$ is a finite element solution computed on a sufficiently fine grid in double precision.
The reference solutions are computed on a mesh with $M=1024$ for all two-dimensional models without a U-Net backbone and on $1021\times1021$, $1024\times1024$, $1009\times1009$, and $1017\times1017$ grids for models with a U-Net backbone at $M=16$, $32$, $64$, and $128$, respectively.
Each reference mesh is obtained by uniform refinement of the corresponding coarse mesh.
For the FE-based models, we evaluate both the piecewise linear solution defined by the predicted nodal coefficients and its elementwise gradient on the reference mesh.
We define the FEM discretization error as the relative $H^1$ error of the finite element solution on the corresponding coarse mesh.
All error comparisons and observed convergence rates are based on unrounded error values.

Unless otherwise stated, all experiments use the following settings.
The proposed architecture is trained with the Adam optimizer.
Its learning rate decreases from $10^{-3}$ to $10^{-5}$ under a cosine decay schedule over the training horizon.
All models with a U-Net backbone use an initial learning rate of $10^{-4}$, as in \cite{jung2026numerically}.
All models are trained for $10{,}000$ epochs with a batch size of $32$.
Training is performed in single precision (float32) with a fixed random seed, and model checkpoints are selected based on the minimum training loss.
The models are implemented in Python with JAX and PyTorch and trained on NVIDIA RTX A6000, RTX 3090, and RTX 5090 GPUs.
All timing measurements are performed on an NVIDIA RTX A6000 GPU.

\subsection{Applicability across Learning Frameworks and Parameter Efficiency} \label{sec:backbone}

We first examine whether the proposed architecture can serve as a backbone in different operator-learning frameworks.
We consider the Poisson problem with homogeneous Dirichlet boundary conditions,
\begin{align}\label{eq:homogeneous_poisson}
-\Delta u = f \quad \text{in } \Omega, \qquad u = 0 \quad \text{on } \partial\Omega, \qquad \Omega=(0,1)^2,
\end{align}
where the source term $f$ is sampled from~\eqref{eq:sinusoidal_samples}.
Experiments are conducted with $M = 16, 32, 64,$ with the grid conventions described at the beginning of this section.

We consider FE-CON~\cite{jung2026numerically}, NeuFENet~\cite{NeuFENet_Khara2024}, supervised FE coefficient learning, and DeepONet~\cite{lu2021learning}.
Within each framework, we compare the architectures with the same formulation, loss function, and training samples.
For a given backbone and mesh, the three FE-based models use the same assembled load vector as input and differ only in their loss functions.
FE-CON, NeuFENet, and supervised FE coefficient learning minimize the FE residual, the discrete FE energy, and the mean squared error in the nodal coefficients, respectively.
For each $M$, all supervised models in this comparison use the nodal values of the FE solution computed on the corresponding coarse mesh as training targets.

\begin{table}[t]
\centering
\caption{Comparison of backbone architectures across learning frameworks. For DeepONet, the counts include the trainable parameters of both the branch and trunk networks.}
\label{tab:framework_comparison}
\setlength{\tabcolsep}{3pt}
\renewcommand{\arraystretch}{1.15}
\resizebox{\textwidth}{!}{
\begin{tabular}{lll*{3}{rc}}
\toprule
& & &
\multicolumn{2}{c}{$M=16$} &
\multicolumn{2}{c}{$M=32$} &
\multicolumn{2}{c}{$M=64$} \\
\cmidrule(lr){4-5}
\cmidrule(lr){6-7}
\cmidrule(lr){8-9}
Training & Method & Backbone
& Params & Rel. $H^1$
& Params & Rel. $H^1$
& Params & Rel. $H^1$ \\
\midrule
& FEM &
&  & 0.1333
&  & 0.0670
&  & 0.0335
\\
\midrule
\multirow{2}{*}{Unsupervised} & \multirow{2}{*}{FE-CON}
& U-Net
& 29.3k & 0.1420
& 481.7k & 0.0692
& 7,760k & 0.0341
\\
& & \textbf{Proposed}
& \textbf{10.2k} & \textbf{0.1333}
& \textbf{28.6k} & \textbf{0.0671}
& \textbf{71.5k} & \textbf{0.0339}
\\
\midrule
\multirow{2}{*}{Unsupervised} & \multirow{2}{*}{NeuFENet}
& U-Net
& 29.3k & 0.1421
& 481.7k & 0.0692
& 7,760k & 0.0344
\\
& & \textbf{Proposed}
& \textbf{10.2k} &\textbf{0.1334}
& \textbf{28.6k} & \textbf{0.0671}
& \textbf{71.5k} & \textbf{0.0342}
\\
\midrule
\multirow{2}{*}{Supervised} & \multirow{2}{*}{\shortstack[l]{FE coefficient\\ learning}}
& U-Net
& 29.3k & 0.1425
& 481.7k & \textbf{0.0703}
& 7,760k & \textbf{0.0394}
\\
& & \textbf{Proposed}
& \textbf{10.2k} & \textbf{0.1338}
& \textbf{28.6k} & 0.0728
& \textbf{71.5k} & 0.0419
\\
\midrule
\midrule
\multirow{3}{*}{Supervised} & \multirow{3}{*}{DeepONet}
& MLP branch
& 136.6k & 0.1096
& 239.0k & 0.2375
& 640.4k & 0.4678
\\
& & CNN branch
& 338.7k & 0.0172
& 863.0k & 0.0234
& 3,484k & 0.0195
\\
& & \textbf{Proposed branch}
& \textbf{82.8k} & \textbf{0.0099}
& \textbf{105.3k} & \textbf{0.0080}
& \textbf{148.2k} & \textbf{0.0077}
\\
\bottomrule
\end{tabular}
}
\end{table}

For DeepONet, we compare the MLP and CNN branches of~\cite{LU2022114778} with the proposed branch.
All three models use the same trunk network architecture and enforce the homogeneous boundary condition exactly.
For each $M$, the branch input consists of the source values at both interior and boundary nodes of the mesh grid corresponding to the parameter $M$.
The MLP branch has three hidden layers of 128 units each and a 128-dimensional output.
For the proposed branch, pooling reduces the spatial dimensions to $4 \times 4$, and a fully connected readout produces 128 coefficients, one for each component of the trunk network output.
All DeepONet models are trained with an initial learning rate of $10^{-3}$.
We evaluate DeepONet predictions at the nodes of the fine reference mesh and compute their gradients at the same nodes by automatic differentiation.
These values are used to evaluate the relative $H^1$ error against the reference finite element solution by elementwise integration.

Table~\ref{tab:framework_comparison} reports the number of trainable parameters and the relative $H^1$ errors over the test samples.
The first row shows the FEM discretization errors on the coarse meshes used by the proposed backbone.
For the FE-based comparisons, the proposed backbone reduces the number of parameters by approximately 65\%--99\% relative to U-Net and maintains comparable accuracy.
In particular, the proposed models trained with the FE-CON and NeuFENet objectives achieve errors close to the corresponding FEM discretization error.
For both objectives, the finite element solution minimizes the discrete loss over the finite element coefficient space and therefore provides a reference for the attainable accuracy.
Peak memory measurements for the two backbones in FE-CON are reported in Appendix~\ref{app:runtime_memory}.

At all three resolutions, DeepONet with the proposed branch achieves the lowest relative $H^1$ error and uses the fewest trainable parameters among the three DeepONet models.
DeepONet represents the solution in the spatial basis learned by its trunk network, so the FE discretization error serves only as a reference for this comparison.
FE-CON and NeuFENet show nearly first-order convergence in the $H^1$ norm, which is consistent with the optimal rate for piecewise linear finite elements.
For DeepONet with the proposed branch, the observed rate decreases from 0.32 to 0.04 over the same refinements.
Across these refinements, the number of coefficients predicted by FE-CON and NeuFENet increases, while the output dimensions of the DeepONet branch and trunk networks remain fixed at 128.

\subsection{Comparison with Existing Methods} \label{sec:baseline_comparison}

We next compare the proposed architecture with Sparse FEONet~\cite{ko2026sparse}, FEONet~\cite{MR4888707}, NeuFENet~\cite{NeuFENet_Khara2024}, and MINN~\cite{Franco2023} on the model problem~\eqref{eq:homogeneous_poisson}.
The proposed backbone is used within FE-CON with the finite element residual loss.
For FEONet, we adopt the fully connected configuration considered in \cite{ko2026sparse}.
The NeuFENet baseline uses the U-Net backbone described in Section~\ref{sec:backbone}.

All methods use the same training and test samples.
For Sparse FEONet, we use the implementation provided by the authors of \cite{ko2026sparse}, with the connectivity constant $C_\ell=2$, $3$, and $6$ for $M=16$, $32$, and $64$, respectively.
For MINN, we use the authors' public implementation of DLROMs \cite{dlroms_Franco} and adopt supervised training with full-batch L-BFGS, as in the original work.

\begin{table}[t]
\centering
\caption{Comparison with existing operator-learning methods.}
\label{tab:baseline_comparison}
\setlength{\tabcolsep}{2.5pt}
\renewcommand{\arraystretch}{1.15}
\resizebox{\textwidth}{!}{
\begin{tabular}{lll*{3}{rc}}
\toprule
& & &
\multicolumn{2}{c}{$M=16$} &
\multicolumn{2}{c}{$M=32$} &
\multicolumn{2}{c}{$M=64$} \\
\cmidrule(lr){4-5}
\cmidrule(lr){6-7}
\cmidrule(lr){8-9}
Training & Method & Loss
& Params & Rel. $H^1$
& Params & Rel. $H^1$
& Params & Rel. $H^1$ \\
\midrule
& FEM  & 
&  & 0.1333
&  & 0.0670
&  & 0.0335
\\
\midrule
Unsupervised & \textbf{Proposed} & FE residual
& \textbf{10.2k} & \textbf{0.1333}
& \textbf{28.6k} & \textbf{0.0671}
& \textbf{71.5k} & \textbf{0.0339}
\\
\midrule
Unsupervised & Sparse FEONet & FE residual
& 23.5k & 0.1334
& 198.8k & 0.0688
& 2,779k & 0.0469
\\
\midrule
Unsupervised & FEONet & FE residual
& 305.1k & 0.1333
& 5,547k & 0.5294
& 94,542k & 0.9969
\\
\midrule
Unsupervised & NeuFENet & FE energy
& 29.3k & 0.1421
& 481.7k & 0.0692
& 7,760k & 0.0344
\\
\midrule
Supervised & MINN & mean squared $L^2$ error
& 23.2k & 0.2410
& 302.7k & 0.4394
& 4,510k & 1.1916
\\
\bottomrule
\end{tabular}
}
\end{table}

Table~\ref{tab:baseline_comparison} reports the number of trainable parameters and the relative $H^1$ errors over the test samples.
The FEM row reports the same discretization errors as in Table~\ref{tab:framework_comparison}.
The proposed method has the fewest trainable parameters and achieves the lowest mean relative $H^1$ error among the compared learning methods at all three resolutions.

The parameter savings become more pronounced as $M$ increases.
At $M = 64$, the proposed model has 71.5k parameters, whereas the other models require between 2,779k and 94,542k parameters.
This corresponds to a reduction of approximately 97.4\%--99.9\%.
Its relative $H^1$ error is 0.0339, close to the FEM discretization error of 0.0335.
These results demonstrate that the proposed architecture achieves high accuracy with substantially fewer parameters under the stated experimental settings.

\subsection{Additional Benchmark Problems}\label{sec:other_model_problems}

We apply the proposed architecture to four benchmark problems that cover mixed boundary conditions, a domain with an interior hole, oscillatory solutions, and a nonlinear equation.
We compare the proposed architecture and U-Net as backbones for FE-CON with triangular elements.
For the linear problems, both backbones use the original formulation described in \cite{jung2026numerically}.

We first consider the Poisson problem with mixed boundary conditions,
\begin{subequations}\label{eq:mixed_poisson}
\begin{align}
    - \Delta u &= f \ \ \quad \textrm{in} \ \ \Omega, \label{Poisson_f} \\
    u &= g_D \quad \textrm{on} \ \partial\Omega_D, \label{Poisson_Diri} \\
    \nabla u \cdot \boldsymbol{n} &= g_N \quad \textrm{on} \ \partial\Omega_N, \label{Poisson_Neu}
\end{align}
\end{subequations}
on $\Omega=(0,1)^2$.
A Neumann condition is imposed on the left boundary and Dirichlet conditions are imposed on the remaining boundaries.
The source term $f$ and the boundary data $g_D$ and $g_N$ are sampled independently from~\eqref{eq:sinusoidal_samples}.

Second, we consider the Poisson problem~\eqref{Poisson_f}--\eqref{Poisson_Diri} on the domain with an interior hole, $\Omega=(0,1)^2\setminus[0.4,0.6]^2$.
Here, $\partial\Omega_D = \partial\Omega$.
Nonhomogeneous Dirichlet conditions are imposed on both the outer and inner boundaries.
The source term and Dirichlet data are sampled independently from~\eqref{eq:sinusoidal_samples}.
The mesh construction and domain-to-image representation follow \cite{jung2026numerically}.

Third, we consider the Helmholtz equation
\begin{subequations}\label{eq:helmholtz_problem}
\begin{align}
\Delta u + \kappa^2 u &= f \ \ \quad \text{in } \ \ \Omega, \\
u &= g_D \quad  \text{on } \ \partial\Omega,
\end{align}
\end{subequations}
on $\Omega=(0,1)^2$ with $\kappa=1$.
The source term and the Dirichlet data are chosen so that the exact solution is $$u(x,y)=\sin(a_1\pi x)\sin(a_2\pi y),$$ 
where $a_1,a_2\in[1,20]$ are sampled independently from the uniform distribution.
For this problem, the exact solution replaces the reference FE solution in the relative $H^1$ error.

Finally, we consider the Ginzburg--Landau equation
\begin{subequations}\label{eq:ginzburg_landau_problem}
\begin{align}
-\epsilon\Delta u - u + u^3 &= f \ \quad \text{in } \ \ \Omega, \\
u &= 0 \ \quad  \text{on } \ \partial\Omega,
\end{align}
\end{subequations}
where $\Omega=(0,1)^2$ and $\epsilon=0.01$.
The source term is defined by
\begin{align*}
f(x,y)=|a_1|\sin^2(b_1x+b_2y)+|a_2|\cos^2(b_3x+b_4y)+0.5,
\end{align*}
with the coefficients sampled as in~\eqref{eq:sinusoidal_samples}.
This choice gives a strictly positive bounded source.
The problem admits a positive solution, whose uniqueness follows from the monotonicity argument of \cite{brezis1986remarks}.
The models are trained by minimizing the nonlinear finite element residual, and the reference solutions are computed by Newton's method.

\begin{table}[t]
\centering
\caption{Relative $H^1$ errors for the benchmark problems under mesh refinement. Both backbones are trained for $10{,}000$ epochs within the FE-CON framework. The values in parentheses are the relative $H^1$ errors of the finite element solutions on the corresponding meshes.}
\label{tab:benchmark_accuracy}
\setlength{\tabcolsep}{4pt}
\renewcommand{\arraystretch}{1.1}
\begin{tabular}{ll cccc}
\toprule
Problem & Backbone & $M = 16$ & $M = 32$ & $M = 64$ & $M = 128$\\
\midrule
\multirow{2}{*}{Poisson}
& Proposed & 0.1113 (0.1106) & 0.0591 (0.0571) & 0.0324 (0.0294) & 0.0197 (0.0150) \\
& U-Net   & 0.1181 (0.1175) & 0.0596 (0.0589) & 0.0395 (0.0298) & 0.0550 (0.0151) \\
\midrule
\multirow{2}{*}{Square-hole}
& Proposed & 0.1248 (0.1184) & 0.0754 (0.0660) & 0.0503 (0.0374) & 0.0442 (0.0214)  \\
& U-Net   &  0.1229 (0.1221) & 0.0675 (0.0668) & 0.0395 (0.0371) & 0.0368 (0.0212) \\
\midrule
\multirow{2}{*}{Helmholtz}
& Proposed & 0.8016 (0.7999) & 0.4957 (0.4932) & 0.2611 (0.2598) & 0.1311 (0.1297) \\
& U-Net   & 0.8412 (0.8405) & 0.5067 (0.5060) & 0.2646 (0.2639) & 0.1312 (0.1307) \\
\midrule
\multirow{2}{*}{Ginzburg--Landau}
& Proposed & 0.3129 (0.3129) & 0.1571 (0.1570) & 0.0786 (0.0786) & 0.0392 (0.0391) \\
& U-Net   & 0.3334 (0.3334) & 0.1623 (0.1623) & 0.0811 (0.0811) & 0.0397 (0.0397) \\
\bottomrule
\end{tabular}
\end{table}

Table~\ref{tab:benchmark_accuracy} reports the relative $H^1$ errors under mesh refinement.
The values in parentheses are the FEM discretization errors on the corresponding coarse meshes.
For the Poisson, Helmholtz, and Ginzburg--Landau problems, the proposed backbone uses substantially fewer parameters than U-Net and attains lower relative $H^1$ errors.
For the Helmholtz and Ginzburg--Landau problems, both backbones attain errors close to the corresponding FEM discretization errors.
For the square-hole problem, the proposed backbone yields larger errors than U-Net.
At $M=128$, an increase in the number of hidden channels from $C=12$ to $C=16$ reduces the relative $H^1$ error of the proposed backbone from 0.0442 to 0.0312, which is lower than the error obtained by U-Net.
Even with $C = 16$, the proposed backbone has 248.2k parameters, compared with 124,361k for U-Net.

\subsection{Parameter Transfer across Grid Resolutions}\label{sec:model_problem_transfer}

We examine parameter transfer from a single source model at $M = 32$ to four target models at $M = 64$, one for each problem in Section~\ref{sec:other_model_problems}.
Both the source model and the Poisson target use the Poisson problem \eqref{eq:mixed_poisson} and the same input distribution.
The square-hole target introduces an interior hole and imposes Dirichlet conditions on both the outer and inner boundaries.
The Helmholtz target changes the PDE and the frequency distribution of the source term.
The exact solution prescribes the Dirichlet data on the entire boundary.
The Ginzburg--Landau target introduces a cubic nonlinearity, homogeneous Dirichlet conditions, and strictly positive source terms.

The source model uses the configuration $(8,12,3)$, and all target models use $(20,12,3)$.
We copy the eight source blocks into the first eight target blocks.
We initialize each of the twelve additional blocks with a copy of the last source block and multiply the kernel and bias of its output projection by the target mesh size.
The effects of the initialization scheme and block order are examined in Appendix~\ref{app:transfer_results}.
After applying this procedure, we initialize a new optimizer and fine-tune all parameters.
The transferred model and the randomly initialized baseline are each trained for 5,000 epochs with the same target architecture and training settings.

For each target problem, the minimum training loss attained by the baseline over 5,000 epochs defines the loss threshold.
We evaluate the baseline at the epoch of minimum training loss and the transferred model at the first epoch at which its training loss is at or below this threshold.
We estimate the training time to each checkpoint by multiplying its epoch number by the measured time per epoch.

\begin{figure}[t!]
    \centering
    \includegraphics[width=\textwidth]{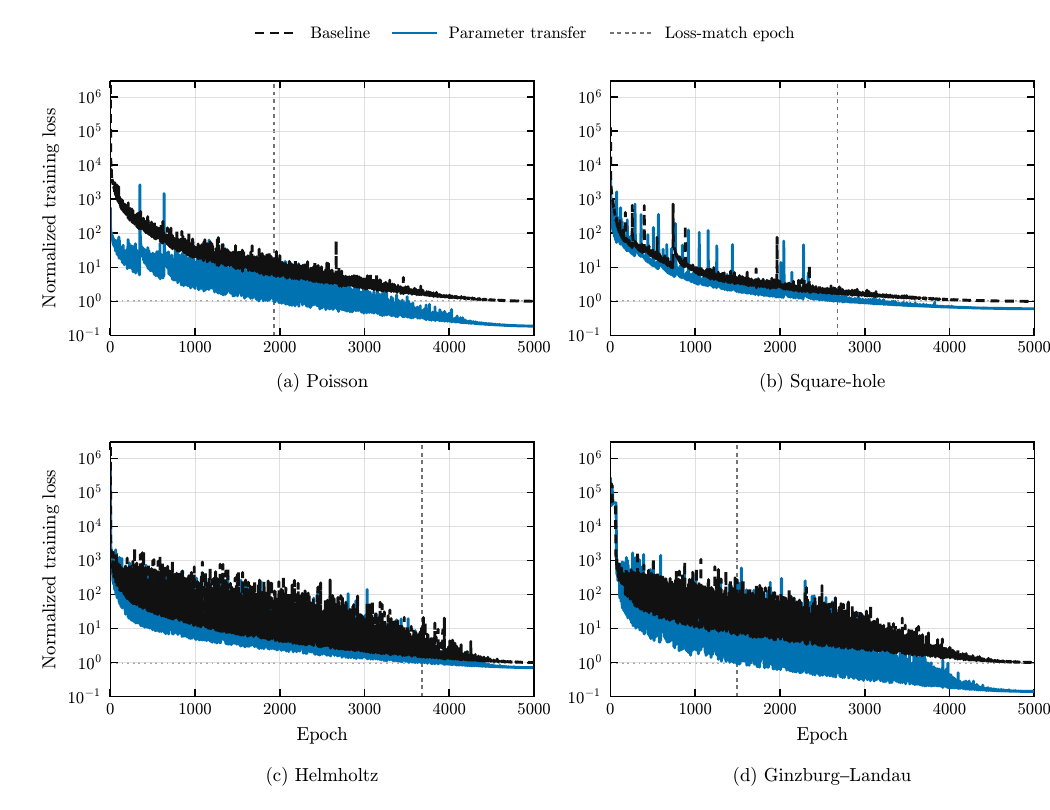}
    \caption{Training-loss trajectories of the baseline and the transferred models at $M=64$. Both losses are normalized by the minimum training loss of the corresponding baseline. The vertical dotted line marks the loss-match epoch.}
    \label{fig:transfer_loss}
\end{figure}

Figure~\ref{fig:transfer_loss} shows the normalized training losses.
In each panel, both losses are normalized by the loss threshold of the corresponding baseline.
The vertical dotted line marks the \emph{loss-match epoch}, that is, the first epoch at which the normalized loss of the transferred model reaches or falls below one.
For all four targets, both losses decrease sharply early in training and more gradually thereafter.
For the mixed-boundary Poisson problem, the transferred model maintains a lower loss than the baseline through most of training.
The two trajectories are closer for the square-hole problem, where the transferred model exhibits occasional upward spikes.
For Helmholtz and Ginzburg--Landau, both trajectories fluctuate, but the transferred model generally attains a lower loss as training progresses.

\begin{table}[t!]
\centering
\caption{Parameter transfer from the mixed-boundary Poisson model at $M=32$ to the target models at $M=64$. For the baseline, Epoch denotes the epoch of minimum training loss. For parameter transfer, Epoch denotes the loss-match epoch. Estimated times (Time) exclude the source training cost.}
\label{tab:transfer_lossmatch}
\setlength{\tabcolsep}{3.5pt}
\renewcommand{\arraystretch}{1.1}
\resizebox{\textwidth}{!}{
\begin{tabular}{l ccc ccc c c}
\toprule
& \multicolumn{3}{c}{Baseline}
& \multicolumn{3}{c}{Parameter transfer}
& Time Reduction & Rel. $H^1$\\
\cmidrule(lr){2-4}\cmidrule(lr){5-7}
Target
& Rel. $H^1$ & Epoch & Time (s)
& Rel. $H^1$ & Epoch & Time (s)
& (\%) & (FEM)\\
\midrule
Poisson          & 0.0384 & 4994 & 31,051 & 0.0399 & 1930 & 12,000 & 61.4 & 0.0294\\
Square-hole      & 0.0571 & 4999 & 30,422 & 0.0542 & 2679 & 16,303 & 46.4 & 0.0374\\
Helmholtz        & 0.2619 & 4983 & 30,277 & 0.2621 & 3682 & 22,372 & 26.1 & 0.2598\\
Ginzburg--Landau & 0.0786 & 4995 & 30,567 & 0.0786 & 1491 &  9,124 & 70.2 & 0.0786\\
\bottomrule
\end{tabular}
}
\end{table}

Table~\ref{tab:transfer_lossmatch} reports the relative $H^1$ errors and the estimated training times at the selected checkpoints.
For all four targets, the transferred models reach the baseline loss threshold in fewer epochs.
Parameter transfer reduces the estimated target training time by $26.1\%$--$70.2\%$.
At the selected checkpoints, the mean relative $H^1$ errors differ from the corresponding baseline errors by at most about 5.1\%.
For Helmholtz and Ginzburg--Landau, both methods attain errors close to the FEM discretization errors at $M = 64$.

The source model requires $10{,}093$ seconds of training and is reused for all four targets.
These results show that parameters learned from the coarse-grid Poisson problem can reduce training time on a finer grid even when the target geometry, boundary conditions, or governing equation changes.

\subsection{Three-Dimensional Extension}\label{sec:3D}

We extend the Poisson problem considered in Section~\ref{sec:backbone} to the three-dimensional domain $\Omega=(0,1)^3$ and discretize the domain with tetrahedral finite elements. 
The proposed architecture extends naturally to three dimensions.
Specifically, each local block uses three-dimensional convolutions and a $1\times 1\times 1$ pointwise projection that maps the internal features to a single output channel.
The block output is therefore a three-dimensional scalar field with one value at each spatial grid index.
In the final output tensor, each entry represents the predicted FE coefficient at the corresponding node.

We consider meshes with $M= 8, 16$ and 32 subdivisions in each coordinate direction.
The source term is the three-dimensional extension of \eqref{eq:sinusoidal_samples},
$$f(x,y,z)=a_1\sin(b_1x+b_2y+b_3z)+a_2\cos(b_4x+b_5y+b_6z),$$
where all eight coefficients are sampled independently from the uniform distribution on $[0,5]$.
For each test sample, we evaluate the relative $H^1$ error against a reference finite element solution on a mesh with $M=256$.
The configuration $(N_b,C,N_c)$ of the proposed architecture is listed in Table~\ref{tab:3d_poisson}.
For Sparse FEONet, the connectivity constant is $C_\ell=2$, $3$, and $6$ for $M=8$, $16$, and $32$, respectively.

\begin{table}[t]
    \centering
    \caption{Relative $H^1$ errors for the three-dimensional Poisson problem and trainable parameter counts under mesh refinement. Errors are means over the $1{,}000$ test samples of the per-sample relative $H^1$ error, measured against a reference solution on an $M=256$ mesh.}
    \label{tab:3d_poisson}
        \begin{tabular}{c c cc rrr}
        \toprule
        & &
        \multicolumn{2}{c}{Rel. $H^1$ error}
        &
        \multicolumn{3}{c}{Parameters} \\
        \cmidrule(lr){3-4}
        \cmidrule(lr){5-7}
        $M$
        & $(N_b,C,N_c)$
        & Proposed
        & FEM
        & Proposed
        & Sparse FEONet
        & FEONet \\
        \midrule
        8
        & $(4,1,2)$
        & 0.4107
        & 0.4105
        & 0.5k
        & 86.8k
        & 708.0k \\

        16
        & $(8,2,2)$
        & 0.2147
        & 0.2145
        & 2.3k
        & 2,651k
        & 68,364k \\

        32
        & $(12,8,3)$
        & 0.1081
        & 0.1080
        & 55.1k
        & 150,689k
        & 5,325,201k \\
        \bottomrule
    \end{tabular}
\end{table}

\normalsize
Table~\ref{tab:3d_poisson} shows that the relative $H^1$ error of the proposed model decreases consistently under mesh refinement and closely follows the corresponding finite-element error at all three mesh resolutions. 
These results demonstrate that the proposed architecture extends effectively to the three-dimensional setting with a small number of trainable parameters.

\section{Conclusion}\label{sec:conclusion}

We proposed a memory-efficient convolutional backbone for coefficient prediction in operator learning on structured grids.
Each local block maintains a fixed hidden width and passes a single scalar field to the next block.
In our two-dimensional FE-CON benchmarks, the proposed backbone required less peak memory than U-Net during inference.
With blockwise activation recomputation, it also required less peak memory during training.
For FE coefficient learning on a fixed two-dimensional grid, we proved uniform approximation of a reference Sparse FEONet on compact input sets and obtained a conditional stability estimate with an additive approximation error.

In the two-dimensional Poisson experiments, the proposed backbone significantly reduced the number of parameters.
With the FE-CON and NeuFENet objectives, its relative $H^1$ errors closely followed the corresponding FE discretization errors.
Among the DeepONet models, the model with the proposed branch had the fewest trainable parameters and the lowest relative $H^1$ error at every resolution.
In the additional FE-CON benchmarks, the proposed backbone gave lower relative $H^1$ errors than U-Net for the mixed-boundary Poisson, Helmholtz, and Ginzburg--Landau problems.
On the square-hole domain, U-Net gave lower errors at every resolution when the proposed backbone used its standard configuration for that resolution.
In three dimensions, the relative $H^1$ error of the proposed model closely matched the FE discretization error for the Poisson problem at all three resolutions.

The convolutional structure also permitted parameter transfer across grid resolutions and model problems.
A source model trained on the coarse-grid Poisson problem provided an initialization for all four fine-grid problems.
The estimated time to reach the baseline loss threshold was shorter for all four target models after transfer, and test errors were comparable.
This benefit extended to targets with a different differential operator or a nonlinear term.

The present backbone relies on structured grid indices to define local convolutional neighborhoods.
Future work will focus on memory-efficient architectures for coefficient prediction on complex geometries for which a structured grid is difficult to construct.
\vskip+1cm

\noindent
\textbf{Declaration of generative AI and AI-assisted technologies in the writing process}\\
The authors used OpenAI Codex to assist with literature searches, the preparation and revision of selected sections, and the review of mathematical arguments and reported numerical results. 
The authors reviewed and edited the manuscript as needed and take full responsibility for its content.
\vskip+.3cm

\noindent
\textbf{Data availability} \\
All data used in this study can be generated from the source code for the numerical experiments. 
The source code will be made publicly available on GitHub upon acceptance of the manuscript.
\vskip+.5cm

\section*{Acknowledgments}
This work was supported by the National Research Foundation of Korea (NRF)
grant funded by the Korea government (MSIT) (RS-2026-25492037 and
RS-2023-00211854).
\vskip+.5cm

\bibliographystyle{abbrv}
\bibliography{references}

\appendix

\section{Additional Architecture and Computational Studies}\label{app:architecture_results}

This appendix provides additional results on architecture selection and computational efficiency within the FE-CON framework.
We evaluate the proposed backbone and compare it with U-Net in the two-dimensional runtime and memory benchmarks.

\subsection{Propagation-Cycle and Architecture Configuration Study} \label{app:propagation_cycle_ablation}

We first report the propagation-cycle ablation used to select the local convolutional block in Section~\ref{sec:network_architecture}.
All results in this subsection are obtained for the mixed-boundary Poisson problem~\eqref{eq:mixed_poisson} with $5{,}000$ training epochs, and the relative $H^1$ errors are evaluated on a validation set of 1,000 samples that is disjoint from both the training and test sets.
Four combinations of standard, depthwise (DW), and pointwise (PW) convolutions are compared at $M=64$.
All configurations use $N_b=20$, $C=12$, and $N_c=3$.

Of the four propagation cycles in Table~\ref{tab:propagation_cycle_configuration}, Standard--DW--PW attains the lowest minimum training loss and the lowest relative $H^1$ error on the validation set.
This propagation cycle is therefore used in the remaining experiments.

\begin{figure}[t]
    \centering
    \includegraphics[width=0.75\textwidth]{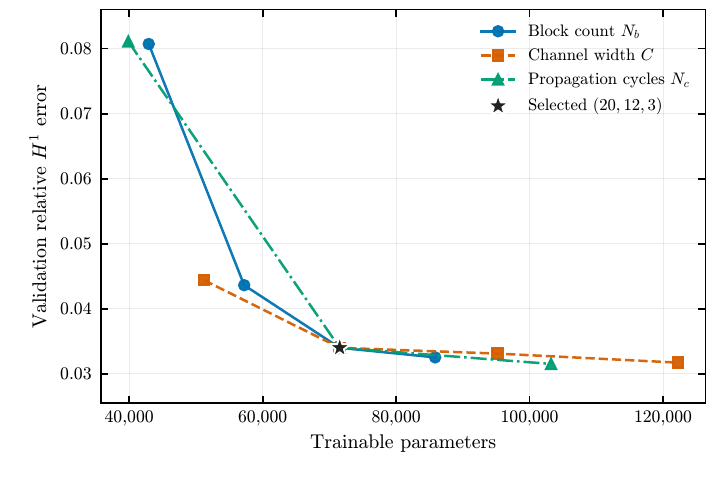}
    \vskip-.3cm
    \caption{
    Validation-set parameter--error sensitivity around the selected configuration $(20,12,3)$ at $M=64$.
    Each curve varies one of $N_b$, $C$, and $N_c$ while keeping the other two quantities fixed.
    }
    \label{fig:architecture_sensitivity}
\end{figure}

Figure~\ref{fig:architecture_sensitivity} illustrates the local parameter--error sensitivity around the selected configuration $(20,12,3)$ at $M=64$.
Each of the eight alternatives differs from the selected configuration in only one parameter: the number of blocks, the hidden-channel width, or the number of propagation cycles.

Table~\ref{tab:additional_architecture_results} reports representative configurations examined at each mesh level.
The configurations used in Section~\ref{sec:numerical_exp} are shown in bold.
At $M=16$ and $32$, increasing the model size beyond the selected configurations gives only small reductions in the validation error relative to the increase in parameter count.
At $M=64$, increasing the block count, channel width, or number of propagation cycles beyond $(20,12,3)$ gives comparatively small additional error reductions over the configurations examined.
At $M=128$, the selected configuration $(28,12,4)$ yields a lower validation error than all three-cycle configurations. It requires fewer parameters than the wider four-cycle configuration and achieves comparable accuracy.

\begin{table}[t]
    \centering
    \caption{Propagation-cycle configurations for the mixed-boundary Poisson problem at $M=64$.}
    \label{tab:propagation_cycle_configuration}
    \begin{tabular}{cccc}
        \toprule
        Propagation cycle
        & Parameters
        & Minimum training loss
        & Validation Rel. $H^1$ \\
        \midrule
        Standard-only
        & 54,980
        & $4.98242\times10^{-3}$
        & 0.1457 \\
        Standard--DW
        & 62,180
        & $4.01660\times10^{-4}$
        & 0.0427 \\
        Standard--PW
        & 64,340
        & $4.82047\times10^{-3}$
        & 0.1409 \\
        Standard--DW--PW
        & 71,540
        & $2.14895\times10^{-4}$
        & 0.0340 \\
        \bottomrule
    \end{tabular}
\end{table}

\begin{table}[ht!]
\begin{center}
\caption{Representative configurations examined for the mixed-boundary Poisson 
problem.} \label{tab:additional_architecture_results}
\begin{tabular}{ccccc}
    \toprule
    $M$
    & $(N_b,C,N_c)$
    & Parameters
    & Minimum training loss
    & Validation Rel. $H^1$ \\
    \midrule

    16 & $(4,6,3)$   & 4,132   & $1.05614\times10^{-2}$ & 0.1169 \\
    16 & $(8,4,3)$   & 4,168   & $8.10489\times10^{-3}$ & 0.1142 \\
    \textbf{16}
       & $\boldsymbol{(4,10,3)}$
       & \textbf{10,244}
       & $\boldsymbol{2.32610\times10^{-3}}$
       & \textbf{0.1102} \\
    16 & $(12,8,3)$  & 20,556  & $8.79998\times10^{-4}$ & 0.1094 \\
    16 & $(12,12,2)$ & 23,916  & $9.62358\times10^{-4}$ & 0.1095 \\
    16 & $(16,12,3)$ & 57,232  & $2.16511\times10^{-4}$ & 0.1089 \\
    \midrule

    32 & $(16,8,3)$  & 27,408  & $1.22442\times10^{-3}$ & 0.0614 \\
    \textbf{32}
       & $\boldsymbol{(8,12,3)}$
       & \textbf{28,616}
       & $\boldsymbol{7.77460\times10^{-4}}$
       & \textbf{0.0599} \\
    32 & $(12,8,4)$  & 29,388  & $5.87432\times10^{-4}$ & 0.0588 \\
    32 & $(12,12,3)$ & 42,924  & $3.87642\times10^{-4}$ & 0.0581 \\
    32 & $(16,12,3)$ & 57,232  & $2.34211\times10^{-4}$ & 0.0574 \\
    32 & $(20,12,3)$ & 71,540  & $1.76962\times10^{-4}$ & 0.0571 \\
    \midrule

    64 & $(20,12,2)$ & 39,860  & $1.90105\times10^{-3}$ & 0.0811 \\
    64 & $(20,10,3)$ & 51,220  & $6.56550\times10^{-4}$ & 0.0444 \\
    64 & $(16,12,3)$ & 57,232  & $4.88050\times10^{-4}$ & 0.0436 \\
    \textbf{64}
       & $\boldsymbol{(20,12,3)}$
       & \textbf{71,540}
       & $\boldsymbol{2.14895\times10^{-4}}$
       & \textbf{0.0340} \\
    64 & $(24,12,3)$ & 85,848  & $1.38000\times10^{-4}$ & 0.0325 \\
    64 & $(20,14,3)$ & 95,220  & $1.54030\times10^{-4}$ & 0.0331 \\
    64 & $(20,12,4)$ & 103,220 & $1.05010\times10^{-4}$ & 0.0315 \\
    \midrule

    128 & $(24,12,3)$ & 85,848  & $1.29346\times10^{-3}$ & 0.1371 \\
    128 & $(28,12,3)$ & 100,156 & $5.64441\times10^{-4}$ & 0.0851 \\
    128 & $(24,12,4)$ & 123,864 & $3.06017\times10^{-4}$ & 0.0578 \\
    128 & $(30,14,3)$ & 142,830 & $2.73567\times10^{-4}$ & 0.0527 \\
    128 & $(40,12,3)$ & 143,080 & $3.23338\times10^{-4}$ & 0.0634 \\
    \textbf{128}
        & $\boldsymbol{(28,12,4)}$
        & \textbf{144,508}
        & $\boldsymbol{1.42504\times10^{-4}}$
        & \textbf{0.0396} \\
    128 & $(24,14,4)$ & 165,336 & $1.34147\times10^{-4}$ & 0.0384 \\
    \bottomrule
\end{tabular}
\end{center}
\end{table}

\subsection{Runtime and Memory Benchmarks}
\label{app:runtime_memory}

We report the full runtime and memory benchmarks used to complement the parameter-count comparison in Section~\ref{sec:backbone}.
All measurements are performed on an idle NVIDIA RTX A6000 GPU.
The proposed and U-Net architectures are evaluated in separate JAX subprocesses.
After five warm-up iterations, the inference throughput is measured over $200$ iterations and the training-step time over $30$ iterations, with device synchronization performed at every iteration.

The inference benchmark reports batch-32 throughput.
The training benchmark uses a batch size of 32 and consists of a forward pass, evaluation of the finite-element residual loss used in the numerical experiments, backward propagation, and an Adam update.
For both backbones, we benchmark training steps without rematerialization (Plain) and with rematerialization (Remat).
For the proposed backbone, rematerialization is applied to each local convolutional block.
Internal activations are recomputed during backpropagation, while the single-channel block interfaces serve as compact checkpoints.
In our U-Net implementation, rematerialization is applied to each double-convolution stage.
The encoder feature maps required by the skip connections are retained until the corresponding decoder stages.
This requirement can limit the memory savings from rematerialization.
JAX records the peak number of bytes in use over the lifetime of each benchmark process.
This period includes initialization, compilation, and warm-up.
We report the results in decimal MB or GB ($1\,\mathrm{MB}=10^6$ bytes, $1\,\mathrm{GB}=10^9$ bytes).
The benchmark uses randomly initialized network parameters.

Table~\ref{tab:memory_benchmark} shows that the proposed backbone uses less peak memory than U-Net at all three resolutions during inference and during training with rematerialization.
Without rematerialization, its peak training memory is higher at $M = 32$ and $64$ and lower at $M = 128$.
At $M = 128$, with rematerialization, peak training memory is 737~MB for the proposed backbone and 20.54~GB for U-Net, a reduction of 96\%.

\begin{table}[t]
    \centering  \setlength{\tabcolsep}{4pt}
    \caption{Peak memory for the proposed and U-Net architectures at batch size $32$, measured on a single idle NVIDIA RTX A6000 GPU. The training step uses the finite-element residual loss of the numerical experiments. Rematerialization recomputes the same function: the loss is unchanged and the relative gradient difference is at most $4.1\times10^{-6}$. Memory is the JAX-reported peak bytes in use.}
    \label{tab:memory_benchmark}
    \begin{tabular}{c l r r rr r}
        \toprule
        & & & & \multicolumn{2}{c}{Training step} & \\
        \cmidrule(lr){5-6}
        $M$ & Backbone & Parameters & Inference & Plain & Remat & Remat/Plain \\
        \midrule
        32  & Proposed     & 28.6k    & \textbf{83 MB}  & 245 MB   & \textbf{83 MB}  & 0.34 \\
        32  & U-Net & 481.7k   & 161 MB          & 165 MB   & 165 MB          & 1.00 \\
        \midrule
        64  & Proposed     & 71.5k    & \textbf{141 MB} & 2.36 GB  & \textbf{145 MB} & 0.06 \\
        64  & U-Net & 7,760k   & 1.38 GB         & 1.44 GB  & 1.44 GB         & 1.00 \\
        \midrule
        128 & Proposed     & 144.5k   & \textbf{409 MB} & 17.27 GB & \textbf{737 MB} & 0.04 \\
        128 & U-Net & 124,361k & 19.54 GB        & 20.55 GB & 20.54 GB        & 1.00 \\
        \bottomrule
    \end{tabular}
\end{table}

Table~\ref{tab:runtime_benchmark} shows that U-Net achieves higher inference throughput and shorter training-step times at all three resolutions for a batch size of 32.
Its inference throughput is 2.72, 3.31, and 1.61 times that of the proposed backbone at $M = 32$, $64$, and $128$, respectively.
At $M = 128$, a training step with rematerialization takes 435 ms for the proposed backbone and 158 ms for U-Net.
At the same batch size, the proposed backbone saves approximately 19.8 GB of peak training memory, which leaves more GPU memory available for other computations.

\begin{table}[t]
    \centering  \setlength{\tabcolsep}{4pt}
    \caption{Runtime measurements for the proposed backbone and U-Net at a batch size of 32 on the same GPU as in Table~\ref{tab:memory_benchmark}. Inference throughput is based on a single-process median, and training-step times are medians of five per-process medians.}\label{tab:runtime_benchmark}
    \begin{tabular}{c l r rr}
        \toprule
        & & & \multicolumn{2}{c}{Training step (ms)} \\
        \cmidrule(lr){4-5}
        $M$ & Backbone & Inference (samples/s) & Plain & Remat \\
        \midrule
        32  & Proposed     & 22,639 & 10.23  & 11.48  \\
        32  & U-Net & 61,660 & 2.13   & 2.44   \\
        \midrule
        64  & Proposed     & 2,694  & 63.97  & 74.39  \\
        64  & U-Net & 8,928  & 13.01  & 15.38  \\
        \midrule
        128 & Proposed     & 444    & 363.32 & 434.71 \\
        128 & U-Net & 717    & 122.74 & 157.68 \\
        \bottomrule
    \end{tabular}
\end{table}

We also measure peak memory for the three-dimensional models in Section~\ref{sec:3D} with the same configurations listed in Table~\ref{tab:3d_poisson}.
At $M = 32$, rematerialization reduces peak training memory from 8.05 GB to 809 MB, a reduction of approximately 90\%.
Peak inference memory is 469 MB.
At the two coarser resolutions, rematerialization yields no measurable reduction in peak training memory.

\section{Additional Parameter-Transfer Studies}
\label{app:transfer_results}

This appendix examines the initialization of appended blocks and source block permutations in the parameter-transfer experiments of Section~\ref{sec:model_problem_transfer}.

\subsection{Appended-Block Initialization and Projection-Scale Sensitivity}
\label{app:appended_block_initialization}

We consider the parameter-transfer experiment from $M = 32$ to $M = 64$ for the mixed-boundary Poisson problem~\eqref{eq:mixed_poisson}.
In all cases, the first eight target blocks are initialized with the parameters of the corresponding source blocks.
For the twelve appended blocks, we compare standard target initialization with initialization from copies of the final source block.
For the latter scheme, we test five scales for the kernel and bias of the output projection layer.

Table~\ref{tab:tail_initialization_study} shows that the target model reaches the baseline loss threshold at 3,519 epochs with standard initialization of the appended blocks.
With copies of the final source block, the loss-match epoch ranges from 1,710 to 2,061 across the five scales, and the relative $H^1$ error ranges from 0.0352 to 0.0399.
The main experiments use the mesh-scaled rule $h = 1/M$ because it sets the projection scale from the target resolution without an additional tuning parameter.

\begin{table}[t]
    \centering
    \setlength{\tabcolsep}{5pt}
    \caption{
    Poisson results for appended-block initialization and output-projection scaling in the $(8,12,3)$-to-$(20,12,3)$ transfer from $M=32$ to $64$, under the setting of Table~\ref{tab:transfer_lossmatch}.
    The relative $H^1$ error is evaluated at the loss-match epoch.
    The mesh-scaled setting $h=1/64$ is used in the main experiments.
    }
    \label{tab:tail_initialization_study}
    \begin{tabular}{l c c c}
        \toprule
        Appended-block initialization
        & Projection scale
        & Loss-match epoch
        & Rel. $H^1$ \\
        \midrule
        Standard target initialization
        & --
        & 3519
        & 0.0390 \\
        Final-source-block
        & 1
        & 1972
        & 0.0355 \\
        Final-source-block
        & 0.1
        & 1904
        & 0.0352 \\
        Final-source-block
        & $h=1/64$
        & 1930
        & 0.0399 \\
        Final-source-block
        & 0.01
        & 1710
        & 0.0362 \\
        Final-source-block
        & 0.001
        & 2061
        & 0.0355 \\
        \bottomrule
    \end{tabular}
\end{table}

\begin{table}[t]
    \centering
    \caption{
    Initial training losses for the mixed-boundary Poisson problem under parameter transfer from $M = 32$ to $M = 64$. A source block is displaced if its position in the target model differs from its original position.
    The median and minimum are computed across the permutations in each row.
    Relative losses are normalized by the initial loss of the original block order.
    For the baseline, the median and minimum are taken over five random initializations.}
    \label{tab:block_order_init_loss}
    \begin{tabular}{c r r r r}
        \toprule
        & & Initial loss & \multicolumn{2}{c}{Relative initial loss} \\
        \cmidrule(lr){3-3}
        \cmidrule(lr){4-5}
        Displaced blocks & Permutations & Median & Median & Minimum \\
        \midrule
        0 & 1      & \textbf{0.545} & 1 & 1 \\
        2 & 28     & 42.2  & 78    & 1.77 \\
        3 & 112    & 123   & 226   & 1.65 \\
        4 & 630    & 230   & 422   & 1.83 \\
        5 & 2,464  & 350   & 643   & 2.04 \\
        6 & 7,420  & 452   & 829   & 2.11 \\
        7 & 14,832 & 558   & 1,024 & 3.23 \\
        8 & 14,833 & 663   & 1,217 & 12.2 \\
        \midrule
        Baseline (no transfer) & -- & 3,580 & 6,571 & 6,520 \\
        \bottomrule
    \end{tabular}
\end{table}

\subsection{Effect of Block Order}
\label{app:block_correspondence}

We examine how source block permutations affect the initial training loss for the mixed-boundary Poisson problem.
In the original block order used in Table~\ref{tab:transfer_lossmatch}, each of the first eight target blocks receives the parameters of the source block with the same index.
For each of 40,320 permutations of the eight source blocks, we compute the initial training loss as the mean loss over all 3,000 training samples before any parameter update.
For every permutation, the twelve appended blocks retain the same initialization as in Section~\ref{sec:model_problem_transfer}.
Each is a copy of the eighth source block with the kernel and bias of its output projection scaled by $h = 1/64$.
For comparison, we also evaluate the initial loss for five random initializations of all twenty blocks of the Poisson baseline in Table~\ref{tab:transfer_lossmatch}.

As shown in Table~\ref{tab:block_order_init_loss}, the original block order yields the lowest initial training loss among all permutations.
The smallest initial loss among the other permutations is 1.65 times that of the original block order.
The lowest initial loss across the five random initializations is more than 6,500 times that of the original block order.
The median initial loss increases substantially with the number of displaced blocks.
Even when all eight blocks are displaced, the median initial loss remains well below that of the baseline.
These results indicate that both the pretrained parameters and the original block order contribute to a favorable initialization of the target model.

\end{document}